\PassOptionsToPackage{pagebackref,breaklinks}{hyperref}
\PassOptionsToPackage{table}{xcolor}
\documentclass[]{xiaomi}

\usepackage[utf8]{inputenc}
\usepackage[T1]{fontenc}
\usepackage{url}
\usepackage{amsfonts}
\usepackage{nicefrac}
\usepackage{microtype}
\usepackage{overpic}
\usepackage{graphicx}
\usepackage{float}
\usepackage{placeins}
\usepackage{array}
\usepackage{tabularx} 
\usepackage{makecell} 
\usepackage{pifont}
\usepackage{textcomp}
\usepackage{booktabs}
\usepackage{multirow}
\usepackage{caption}
\usepackage{amsmath}
\usepackage{amssymb}
\usepackage{ragged2e}
\usepackage{enumitem}
\usepackage{wrapfig}
\usepackage{xspace}
\usepackage{titlesec}
\usepackage{pgfplots}
\pgfplotsset{compat=1.18}

\usepackage{algorithm}
\usepackage{algpseudocode}
\usepackage{tikz}
\usetikzlibrary{arrows.meta,positioning,fit,calc,shapes.geometric,shapes.misc,backgrounds,decorations.pathreplacing,shadows}

\definecolor{cCommit}{HTML}{2E8B57}
\definecolor{cReject}{HTML}{C0392B}
\definecolor{cPlan}{HTML}{2C6FB7}
\definecolor{cLedger}{HTML}{D68910}
\definecolor{cReplan}{HTML}{7D3C98}
\definecolor{cMemory}{HTML}{117A8B}
\definecolor{cGray}{HTML}{7F8C8D}
\definecolor{cBest}{HTML}{E8F4EA}

\newcommand{\method}{\textsc{TreeHarness}\xspace}

\title{TreeHarness: Verified Task-Decomposed Search Trees for Experience Retrieval and a Causal Data Engine toward Recursive Self-Improvement}

\author[1]{Jinfan Liu}
\author[2]{Pei Liu}
\author[3,*]{Shikun Huang}
\author[3]{Yuru Wang}
\author[1]{Wuze Zhang}
\author[4]{Jun Ma}
\author[3]{Kai Qiu}
\author[3]{Hongwei Xie}
\author[3]{Bin Wang}
\author[3]{Guang Chen}
\author[3]{Hangjun Ye}
\author[3,\dagger]{Zehan Zhang}
\author[1,\ddag]{Bingbing Ni}

\affiliation[1]{Shanghai Jiao Tong University}
\affiliation[2]{The Hong Kong University of Science and Technology (Guangzhou)}
\affiliation[3]{Xiaomi Corporation}
\affiliation[4]{The Hong Kong University of Science and Technology}

\contribution[*]{Project leader}
\contribution[\dagger]{Co-corresponding author}
\contribution[\ddag]{Corresponding author}

\abstract{World action models (WAMs) succeed on most atomic manipulation tasks but fail on long-horizon composite tasks, as they tend to forget the task state across interdependent subtasks. Unaware of the causal effects of their actions, they are also unable to determine where to backtrack after a failure. We cast long-horizon execution in simulation as a search problem and present \method, a harness that decomposes each task into Task, Subtask, Manipulation, and Step and attributes every failure to the layer where it occurs. Action candidates come from the WAM prompted at multiple task layers and from analytic actions, which improves the exploration of the capability space of the model. The resulting search trees serve as experience for similar situations and as a causal data engine that reveals the capability deficits of the WAM. Fine-tuning the WAM with this engine strengthens its ability to follow instructions at every task layer, which fundamentally improves long-horizon success and points toward recursive self-improvement. On RoboCasa365, \method with a frozen WAM reaches 78.7\% on the official protocol and 75.6\% in unseen kitchens without restoring any state, above the policy alone and agent harnesses on the same policy, and 90.6\% and 89.6\% with checkpoint restore.}

\date{December 2026}

\begin{document}
\addtolength{\headsep}{\headheight}
\setlength{\headheight}{33pt}
\addtolength{\headsep}{-\headheight}
\thispagestyle{firstheader}
\maketitle

\begin{figure}[H]
  \centering
  \includegraphics[width=\linewidth]{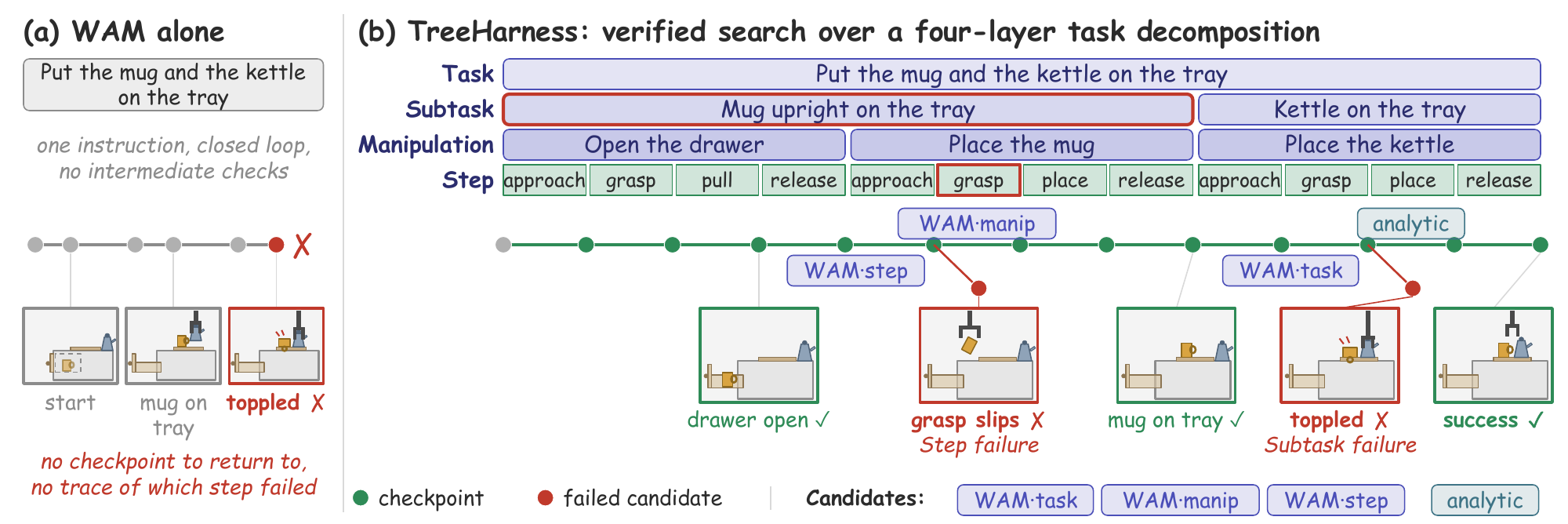}
  \caption{\textbf{Comparison between executing a WAM alone and searching with \method.}
  \textbf{(a)}~Executed alone, the WAM knocks the mug over and cannot explicitly tell which step failed and should be retried.
  \textbf{(b)}~\method decomposes the task into four layers and stores every verified Step as a checkpoint.
  A slipping grasp (Step failure) and a toppled mug (Subtask failure) are retried from the preceding checkpoint with other action candidates, and the task is completed along a verified path.}
  \label{fig:teaser}
\end{figure}

\begin{figure}[H]
  \centering
  \includegraphics[width=\linewidth]{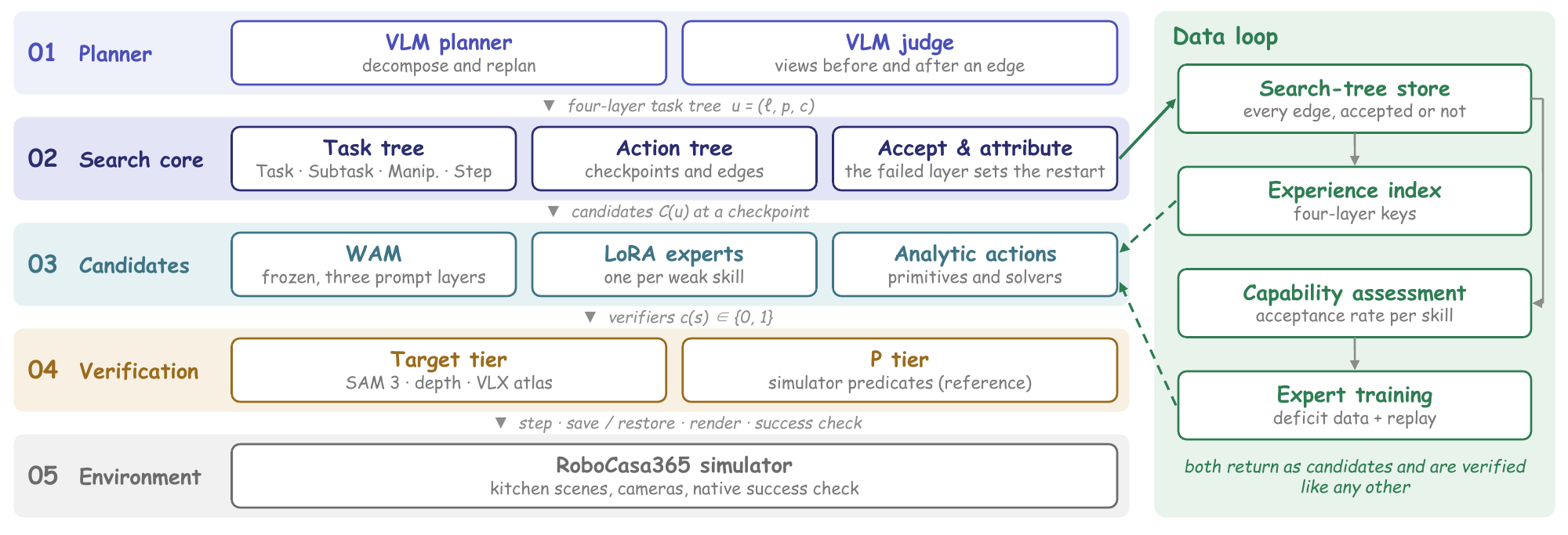}
  \caption{\textbf{System architecture.} Five layers from the VLM planner to the simulator, each exposing one interface, so the policy, the VLM, and the verification tools can be replaced. The data loop stores every search tree and returns retrieved records and admitted experts to the candidates.}
  \label{fig:arch}
\end{figure}

\begin{figure}[H]
  \centering
  \includegraphics[width=\linewidth]{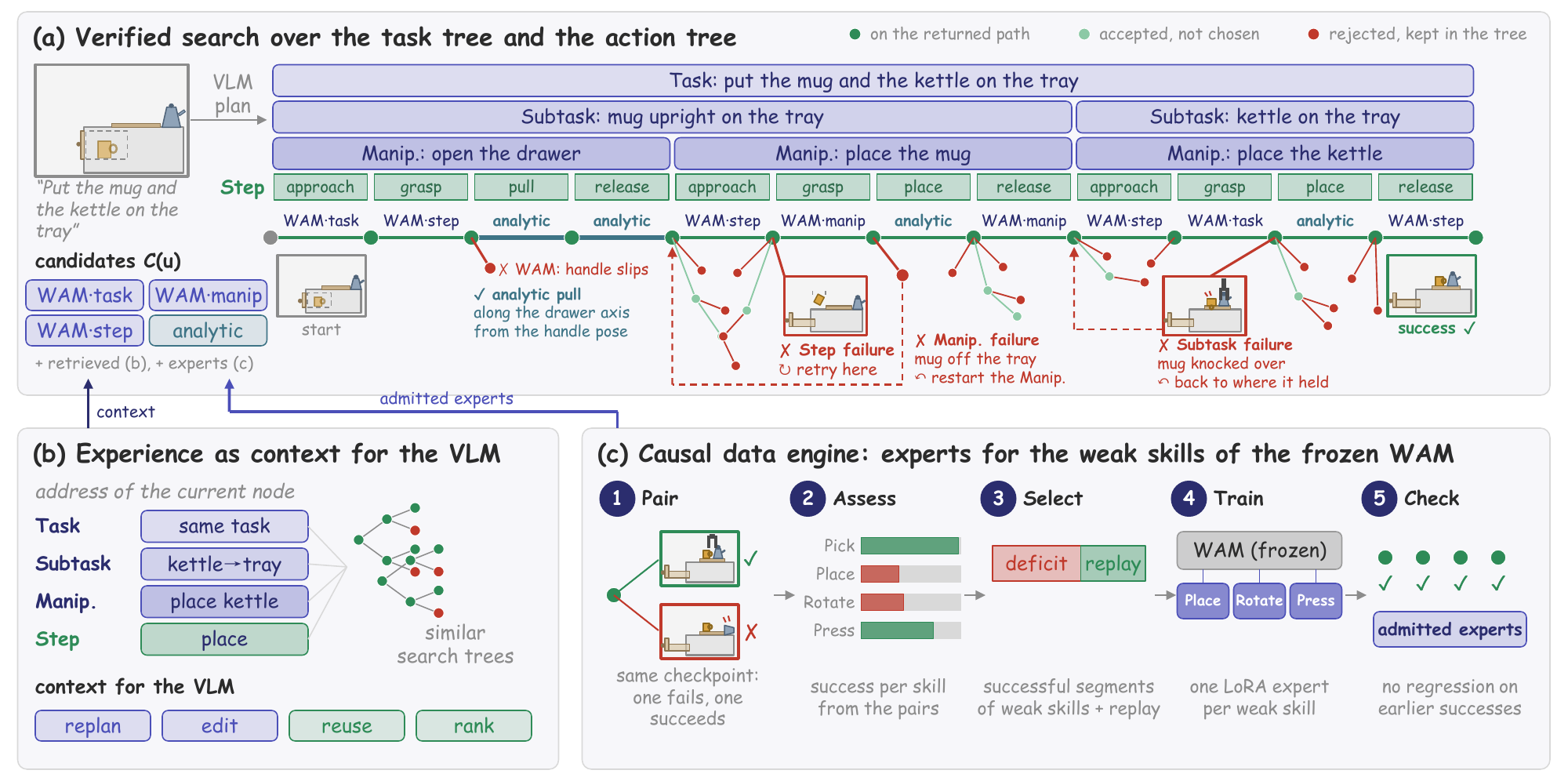}
  \caption{\textbf{Overview of \method.} \textbf{(a)}~A VLM decomposes the task into a four-layer task tree, and the search grows an action tree of checkpoints beneath it. At each checkpoint, the WAM prompted at three layers and analytic actions propose action candidates. An outcome is kept only if the success conditions hold, and a failure sends the search back to the layer it broke. \textbf{(b)}~Similar search trees, retrieved by the four-layer index, help the VLM replan, edit instructions, reuse actions, and rank action candidates. \textbf{(c)}~Checkpoints where one candidate failed and another succeeded reveal the capability deficits of the WAM, and experts trained on them join the action candidates as a form of recursive self-improvement.}
  \label{fig:overview}
\end{figure}

\section{Introduction}
\label{sec:intro}

World action models (WAMs) predict future frames while generating actions, and they achieve about 87--90\% success on single atomic tasks across major benchmarks~\cite{awomo,robocasa365}. On long-horizon composite tasks, their success drops to 20--60\%, as the complex spatio-temporal dependencies among subtasks lead the model to lose track of the task state and execute unstably. Even successful episodes largely rely on favorable sampling or numerous over-budget attempts, without capturing the causal relationship between the task and its actions. This calls for a harness that splits a long rollout into short, verifiable segments, identifies the segment where a failure occurs, and retries from it in a principled manner.

Existing methods build such harnesses by wrapping a pretrained policy with test-time search, including verifier-based action selection~\cite{robomonkey}, value-guided tree search~\cite{vlaps,vvlaps,sva}, agentic orchestration~\cite{harnessvla}, and subtask-level search~\cite{baton}. On long-horizon tasks, these methods remain limited in three respects. First, they assess actions coarsely~\cite{baton} and without causal attribution, checking only the final outcome and overlooking the causal process that leads there. Second, their homogeneous action candidates cover only a few of the ways the model could succeed, although each decomposed atomic subtask is simple enough to be completed by a WAM under different instructions, a motion primitive, or a closed-loop solver. Third, current WAMs are tied to task-level instructions and often fail to follow the atomic instructions that decomposition requires.

The key observation behind our approach is that a well-trained WAM already produces good actions under task-level instructions but, after a failure, cannot determine where to backtrack or which action to retry. We therefore formulate embodied tasks in simulation as a search problem, in which action candidates are search steps, simulator states are search nodes, and stage-wise causal verification constrains the direction of the search. The objective is a path that is successful, causally sound, and minimal in budget.

Building on this formulation, we present \method, which decomposes each task into four layers: Task, Subtask, Manipulation, and Step (\cref{fig:teaser}). This decomposition precisely attributes each failure to the layer where it occurs, and the attribution is used to evaluate the model, select action candidates, and generate causal data. Action candidates follow the same four layers, comprising WAM actions prompted with task, manipulation, or step instructions, together with geometry-based motion primitives and solvers. These action candidates keep the search diverse and make full use of the model. We further reuse the search trees as experience indexed by the four layers to guide action generation in similar situations.

Beyond task success, the resulting search trees of \method form a causal data engine that naturally yields both positive and negative samples. Each sample records a Step, its starting state, the executed action candidate, and the verification result. Aggregated across search trees, these samples reveal the capability deficits of the WAM across the layers of the task decomposition. Fine-tuning the WAM on these samples improves the corresponding capabilities and thus provides a direction for recursive self-improvement.

Experiments on RoboCasa365~\cite{robocasa365} show that \method without restoring any state reaches 78.7\% on the official protocol and 75.6\% in unseen kitchens, above the policy alone and agent harnesses on the same policy, and 90.6\% and 89.6\% with checkpoint restore. Analysis of the search trees reveals the capability deficits of the WAM, and an expert fine-tuned on the causal data completes 62.2\% of held-out release Steps against 10.4\% for the base WAM and raises the search from 75.6\% to 78.8\%. We further report how experience improves the search and characterize the causal data that the search produces. Our contributions are as follows:
\begin{itemize}
  \item We propose \method, a causally verified search harness for frozen WAMs, which decomposes each task into four layers and attributes every failure to the layer where it occurs (\cref{sec:search,sec:recovery}).
  \item We design action candidates for every layer of the task decomposition to diversify the search, and reuse search trees as experience to guide action generation in similar situations (\cref{sec:memory}).
  \item We collect positive and negative samples from the search trees as a causal data engine, and show that fine-tuning the WAM on them improves its capabilities and the efficiency of subsequent searches, which provides a direction for recursive self-improvement (\cref{sec:exp}).
\end{itemize}

\section{Related Work}
\label{sec:related}

\paragraph{Policies for long-horizon manipulation.}
Vision-language-action models and world action models (WAMs), which also predict consequences~\cite{awomo}, are reliable on atomic skills of RoboCasa365~\cite{robocasa365} and RoboDojo~\cite{robodojo} but degrade on composite tasks. Language-model planners split such tasks into skills scored by affordance~\cite{saycan}, corrected by language feedback~\cite{innermonologue}, or written as code~\cite{codeaspolicies}, and task-and-motion planning checks geometric feasibility before acting~\cite{garrett2021tamp}. \method keeps a frozen WAM for contact-rich motion and accepts a step only when those conditions are confirmed.

\paragraph{Test-time search and agent harnesses.}
Test-time methods select candidate actions with a learned verifier~\cite{robomonkey}, guide simulated tree search with policy priors~\cite{vlaps} or learned value estimates~\cite{vvlaps}, or distill simulated search into an action evaluator deployed without a simulator~\cite{sva}. Agent harnesses pair a language-model planner with tools. HexaShell acts through inverse kinematics~\cite{hexashell}, Auriga and HexaAnything write programs against robot tools~\cite{auriga,hexaanything}, and Harness VLA, PyRUA-Lean, and Zetta call a frozen policy, Zetta also evolving code critics and recovery skills~\cite{harnessvla,pyrualean,zetta}. uni-robot-agent provides a unified robot-use harness for open models~\cite{yuan2026democratizing}. These harnesses use planner judgments, program checks, or runtime critics to govern execution and recovery. \method decomposes a task down to single contact phases, verifies each against the conditions of the success check, attributes a failure to the layer whose condition broke, and greedily keeps the first verified candidate at each node, so a solved prefix is never redone.

\paragraph{Experience and self-improvement.}
Agents reuse successful observation--action segments~\cite{osm}, learned interaction skills~\cite{skillweaver}, validated recovery supervision~\cite{magmagen}, subtask hand-overs~\cite{baton}, or experience gathered by exploration~\cite{vista}. Others train the planner on validated traces~\cite{hexaanything} or retrain the policy on rollouts from states where it fails~\cite{embodirsi,pld}. MAGMA-GEN validates corrections by re-executing candidates from the same state under matched conditions~\cite{magmagen}. Indexed by layer, the search trees of \method supply experience at the granularity needed, as Step candidates or Subtask planning context, and their failures measure what the policy cannot do, so a failed and a successful candidate from one checkpoint natively train an expert.

\section{Method}
\label{sec:method}

The key idea of \method is to treat embodied tasks in simulation as a dual search that decouples task planning from task execution (\cref{fig:overview}). For task planning, the long-horizon task is decomposed into multiple short subgoals. For task execution, multiple actions are tried to find one that completes each subgoal, and its execution result is evaluated to drive new task decompositions and execution attempts. As the search iterates, the resulting task tree and action tree shape each other and grow to cover both the semantic space of task decompositions and the action space of the WAM. These search trees reveal the strengths and weaknesses of the model, and they serve as data natively annotated with causal labels for the recursive self-improvement of the model, which leads to better performance.

\subsection{Search over Task and Action Trees}
\label{sec:search}
\label{sec:verify}
\label{sec:recovery}
\label{sec:goal}

\paragraph{Task tree.}
A WAM loses track of the task state over a long rollout, so \method first splits the task into short subgoals that can each be verified. A VLM decomposes the task instruction into four strictly nested layers, each ensuring a different scope: 1)~the Task, verified by the success check of the environment, ensures the overall outcome; 2)~Subtasks, the goal states that the success check requires, such as \emph{the mug stands upright on the tray}, ensure that each goal persists while later ones are pursued; 3)~Manipulations, each a complete contact with one object for a Subtask, such as opening a drawer, ensure that the right object is handled in the right way; and 4)~Steps, namely approach, contact, act, and release, ensure that each stage of a contact is completed. For the task in \cref{fig:overview}, the Subtask \emph{the mug stands upright on the tray} needs two Manipulations, opening the drawer that holds the mug and placing the mug on the tray. The four Step types are abstract stages: for a concrete Manipulation, the VLM derives each Step from its object and goal, such as \emph{grasp the drawer handle} for contact and \emph{pull the drawer open} for act. Each node $u$ of the resulting task tree $\mathcal{T}$ has a layer, an instruction $p_u$, and a binary verifier $c_u$ of what it ensures. For the drawer above, the contact Step checks that the gripper holds the handle, the act Step that the drawer has moved out, and the Manipulation that the drawer stays open after release. As a result, every failure can be traced to the layer responsible for it, which also tells the search where to resume.

\paragraph{Action tree.}
The task tree states what must be done, and the action tree searches how to do it. Each Step $u$ can be completed by multiple candidates, namely the WAM $\pi$ prompted with the instruction of the Task $u_T$, of the enclosing Manipulation $u_M$, or of $u$ itself, and analytic actions computed from grounded object poses, such as pulling along the axis of a drawer or opening the gripper above a target:
\begin{small}
\begin{equation}
  \mathcal{C}(u)=\bigl\{\pi(\cdot\mid p_{u_T}),\;\pi(\cdot\mid p_{u_M}),\;\pi(\cdot\mid p_{u})\bigr\}\;\cup\;\mathcal{C}_{\mathrm{ana}}(u).
  \label{eq:candidates}
\end{equation}
\end{small}
The three layers cover the instruction granularities the WAM follows. A derived Step states the goal, not necessarily the words the WAM follows best, so after a failure the VLM may edit the instruction of a candidate from the recorded failure. The edit keeps the Step, its object, and its verifier, and only rephrases how the goal is asked for. The nodes of the action tree $\mathcal{A}$ are checkpoints $n=(s,m,u)$ that store the simulator state $s$, the memory $m$ of the WAM, and the Step $u$ being completed, and its edges are executed candidates whose outcomes pass verification. Both trees branch: repeated failures make the VLM propose alternative decompositions, and at each checkpoint the VLM chooses which candidate to try next, including a task-level WAM edge that can complete several Steps, so the policy alone is one branch. The two trees grow in alternation until a path from the initial checkpoint $n_0$ reaches a state that passes the success check of the task, or until the time budget $T$ runs out.

\paragraph{Verification and backtracking.}
The outcome $s'$ of a candidate executed from $n=(s,m,u)$ is accepted only if the Step is done and every Subtask goal reached before still holds:
\begin{small}
\begin{equation}
  \mathrm{acc}(n\to n')=c_u(s')\cdot\!\!\prod_{h\in H(n)}\!\! c_h(s'),
  \label{eq:accept}
\end{equation}
\end{small}
where $c_u$ also checks every Manipulation and Subtask that ends with $u$, and $H(n)$ contains the Subtasks achieved on the path to $n$. An action that places the kettle but topples the mug is therefore rejected. In the target tier, verifiers ground the objects of a node in camera views with SAM3~\cite{sam3} and VLX-Seek~\cite{omailab2026vlxseek} and let the VLM judge the condition; in the P tier, they read simulator predicates. A rejected outcome is attributed to the highest layer $\lambda$ whose verifier fails, since such a failure cannot be repaired at a lower layer, and this layer decides the checkpoint from which the search resumes:
\begin{small}
\begin{equation}
  n_{\mathrm{res}}=\begin{cases}
    n, & \lambda=\text{Step},\\
    \text{start of the Manipulation}, & \lambda=\text{Manipulation},\\
    \text{latest $n$ where the goal still held}, & \lambda=\text{Subtask}.
  \end{cases}
  \label{eq:resume}
\end{equation}
\end{small}
A Step failure thus tries another candidate at $n$, and an exhausted checkpoint passes its failure to the layer above. When every candidate under a Subtask fails, the VLM rewrites the remaining task tree from the recorded failures as a sibling branch sharing the verified prefix. Without restore, as on a real robot, every resumption starts from the current state instead: the search retries, edits, or replans there but never returns to a saved state. In both modes, the search redoes only the layer where a failure occurs, as summarized in \cref{alg:search}.

\begin{algorithm}[t]
\caption{Search over the task and action trees}
\label{alg:search}
\small
\begin{algorithmic}[1]
\State VLM decomposes the task into the task tree $\mathcal{T}$; open the root checkpoint $n_0$
\While{the success check fails and time $<T$}
  \State VLM picks an open checkpoint $n=(s,m,u)$ and a candidate $a\in\mathcal{C}(u)$, with experience as context
  \State execute $a$ from $n$ and observe $s'$
  \If{$\mathrm{acc}(n\to n')=1$} \State add $n'$ as a child of $n$ and open the next Step
  \Else \State attribute the failure to its layer $\lambda$ and record it
    \State resume from $n_{\mathrm{res}}$ (\cref{eq:resume}), or from the current state without restore
    \State if the Step keeps failing, edit the instruction; if a Subtask keeps failing, replan it
  \EndIf
\EndWhile
\end{algorithmic}
\end{algorithm}

\begin{figure}[H]
  \centering
  \includegraphics[width=\textwidth]{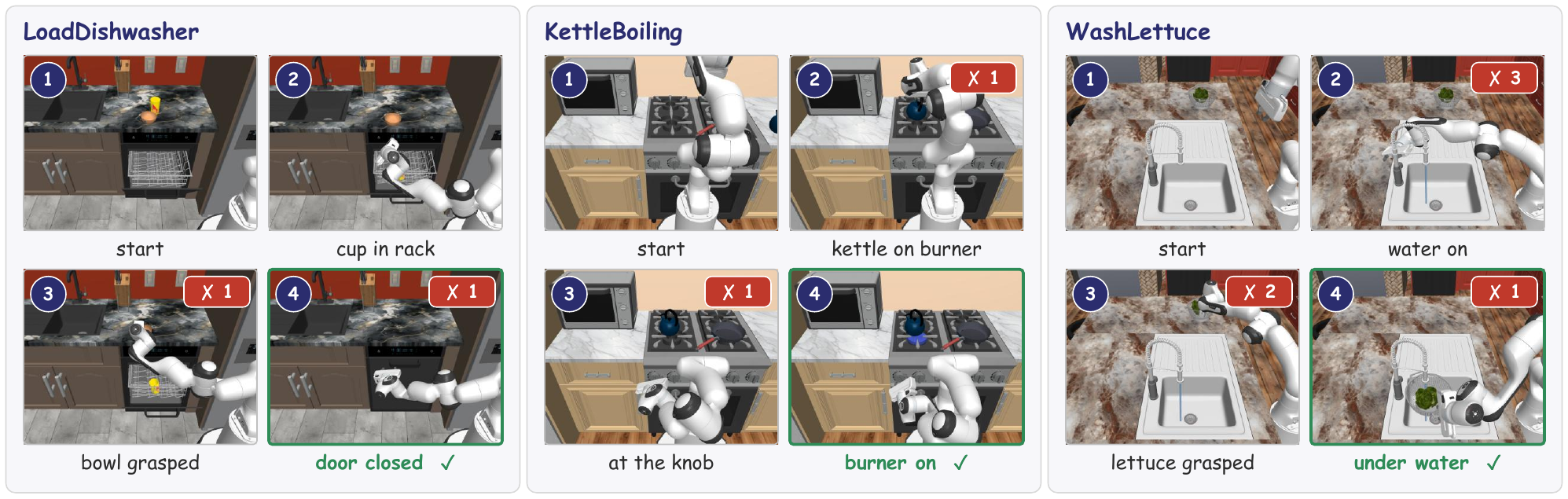}
  \caption{\textbf{Verified paths found by \method.} Each panel shows four checkpoints on the returned path from one fixed camera: the start and the state reached after each Manipulation. {\ding{55}}\,$n$: $n$ candidates rejected before reaching that state, kept in the search tree.}
  \label{fig:qualcells}
\end{figure}

\subsection{Experience Retrieval}
\label{sec:memory}

A search in a new scene does not know which decompositions and candidates will work, but search trees of similar situations already record what was tried and what was verified. \method indexes every node of these trees by its four-layer address, namely the task, the Subtask goal, the object role and operation of the Manipulation, and the type of the Step, and stores with it the decomposition, the instructions sent to the WAM, the outcome and failure layer of each candidate, and keyframes. At a node of the current search, records whose addresses match at the deepest layers are retrieved and given to the VLM as context, as in \cref{fig:overview}(b). A record of placing a bowl into a cabinet, for example, matches placing a cup there at every layer but the object. The VLM uses them to replan a Subtask after a recorded decomposition, to edit an instruction after one that worked, to reuse a verified action sequence as an extra candidate, and to rank the candidates of the node. Failed records are kept, so the VLM also sees what did not work in a similar situation. Retrieved candidates pass the same verification as any other, so experience can save search but cannot admit a wrong outcome, and records from the scene being solved are never used.

\subsection{Causal Data Engine}
\label{sec:engine}

Aggregated over many trees, the outcomes of the search measure what the WAM can and cannot do. All candidates at a checkpoint start from the identical state and memory, so their outcomes differ only in the executed action, and an accepted and a rejected edge from the same checkpoint form an interventional comparison. Each tried edge therefore yields a causally annotated sample $(n,p,a,y,\lambda)$ of the checkpoint, the prompting instruction, the action, the verification result $y=\mathrm{acc}(n\to n')$, and the layer $\lambda$ of a failure.

\paragraph{Capability assessment.}
The assessment first counts the samples. For each kind of Step, object category, and instruction layer, it gives the acceptance rate of the WAM and the number of samples behind it, and it separates failures of the generated action from failures of execution, such as an interrupted environment, and of verification, so that a misjudged outcome is not counted against the model. The VLM then reads the evidence of the remaining failures, namely the keyframes, the verifier reports, and whether another candidate succeeded from the same checkpoint, and names their cause in semantic terms, such as not reaching the target, dropping the object while it is held, or placing it without effect. Rates that are low and well supported identify the capability deficits of the WAM.

\paragraph{Fine-tuning without forgetting.}
For each deficit $j$, the teacher data come from checkpoints where every WAM draw failed and another candidate succeeded. Each success must also pass a strict check, such as the object staying still for a while after release, so that a lucky or partial outcome does not become a teacher. The segment from the checkpoint to the end of its Step is relabeled with the instruction of its task-tree node, and whole cells are held out for evaluation. \method fine-tunes an expert $\pi_j$ as a low-rank adapter~\cite{lora} on the frozen WAM, using these segments $\mathcal{D}_j^{+}$ and a replay set $\mathcal{D}_{\mathrm{rep}}$ of accepted segments of other skills:
\begin{small}
\begin{equation}
  \theta_j=\arg\min_{\theta}\;\mathbb{E}_{(o,p,a)\sim\mathcal{D}_j^{+}\cup\mathcal{D}_{\mathrm{rep}}}\,\mathcal{L}_{\pi}\bigl(a\mid o,p;\theta\bigr),
  \label{eq:expert}
\end{equation}
\end{small}
where $o$ is the observation history and $\mathcal{L}_\pi$ is the training loss of the WAM. The task tree routes each Step to the expert of its skill, so the experts form a mixture that strengthens instruction following at every task layer. Forgetting is avoided by construction: the base WAM is never modified and remains a candidate at every checkpoint, each expert serves only the Steps of its skill, and an expert is admitted only if replaying the saved checkpoints of earlier successes shows no regression. Each admitted expert is one more WAM candidate at the Steps of its skill.

\section{Experiments}
\label{sec:exp}
\setlength{\textfloatsep}{8pt plus 2pt minus 2pt}\setlength{\dbltextfloatsep}{8pt plus 2pt minus 2pt}
\providecommand{\todo}[1]{{\color{red}[TODO: #1]}}
\providecommand{\tbd}{{\color{red}TBD}}

We evaluate \method on RoboCasa365~\cite{robocasa365} along three questions: whether search over task and action trees raises the long-horizon success of a frozen WAM beyond existing methods (\cref{sec:exp:main,sec:exp:gen}), what the trees reveal about WAM deficits and whether they help fix them (\cref{sec:exp:memory,sec:exp:engine}), and how much each component contributes (\cref{sec:exp:ablation}).

\begin{table}[H]
  \centering
  \caption{\textbf{Success rate (\%) on the official protocol} (1{,}500 cells in pretraining kitchens). Grey rows rely on the simulator: ``+ restore'' returns to saved checkpoints, and $^\dagger$ also verifies with simulator state. Among the other rows, the best value is in bold and the second underlined.}
  \label{tab:main}
  \footnotesize
  \setlength{\tabcolsep}{4pt}
  \resizebox{0.82\linewidth}{!}{%
  \begin{tabular}{@{}lcccc@{}}
    \toprule
    Method & Atomic & Comp.\ seen & Comp.\ unseen & All \\
    \midrule
    HexaShell~\cite{hexashell} & 91.1 & \textbf{85.0} & \textbf{80.0} & \textbf{85.6} \\
    \midrule
    \multicolumn{5}{@{}l}{\emph{Awomo-0.5I}} \\
    \quad Policy alone & 86.7 & 55.4 & 44.8 & 63.3 \\
    \quad RPent~\cite{harnessvla} & 90.7 & 59.4 & 48.5 & 67.2 \\
    \quad \method & \textbf{95.4} & \underline{76.3} & \underline{62.3} & \underline{78.7} \\
    \quad \textcolor{gray}{\method{} + restore} & \textcolor{gray}{99.3} & \textcolor{gray}{91.5} & \textcolor{gray}{80.0} & \textcolor{gray}{90.6} \\
    \quad \textcolor{gray}{\method{} + restore$^\dagger$} & \textcolor{gray}{\textbf{99.8}} & \textcolor{gray}{\textbf{99.8}} & \textcolor{gray}{\textbf{99.2}} & \textcolor{gray}{\textbf{99.6}} \\
    \midrule
    \multicolumn{5}{@{}l}{\emph{Xiaomi-Robotics-1}} \\
    \quad Policy alone & 82.8 & 57.1 & 32.9 & 58.6 \\
    \quad RPent~\cite{harnessvla} & 89.8 & 51.9 & 40.2 & 61.8 \\
    \quad \method & \underline{91.7} & 62.9 & 36.9 & 64.9 \\
    \quad \textcolor{gray}{\method{} + restore} & \textcolor{gray}{97.6} & \textcolor{gray}{86.5} & \textcolor{gray}{56.9} & \textcolor{gray}{81.0} \\
    \quad \textcolor{gray}{\method{} + restore$^\dagger$} & \textcolor{gray}{\textbf{99.3}} & \textcolor{gray}{\textbf{89.4}} & \textcolor{gray}{\textbf{65.0}} & \textcolor{gray}{\textbf{85.1}} \\
    \bottomrule
  \end{tabular}}
\end{table}

\begin{table}[H]
  \centering
  \caption{\textbf{Success rate (\%) on the agent protocol} (250 cells in target kitchens, seeds 1--5). Grey rows rely on the simulator: ``+ restore'' returns to saved checkpoints, and $^\dagger$ also verifies with simulator state. Among the other rows, the best value is in bold and the second underlined.}
  \label{tab:gen}
  \footnotesize
  \setlength{\tabcolsep}{4pt}
  \resizebox{0.82\linewidth}{!}{%
  \begin{tabular}{@{}lcccc@{}}
    \toprule
    Method & Atomic & Comp.\ seen & Comp.\ unseen & All \\
    \midrule
    Auriga~\cite{auriga} & \underline{92.2} & 67.5 & \textbf{57.5} & 73.2 \\
    \midrule
    \multicolumn{5}{@{}l}{\emph{Awomo-0.5I}} \\
    \quad Policy alone & 90.0 & 61.3 & 32.5 & 62.4 \\
    \quad RPent~\cite{harnessvla} & 91.1 & 66.3 & 35.0 & 65.2 \\
    \quad PyRUA-Lean~\cite{pyrualean} & \underline{92.2} & \underline{75.0} & \underline{53.8} & \underline{74.4} \\
    \quad \method & \textbf{94.4} & \textbf{76.3} & \underline{53.8} & \textbf{75.6} \\
    \quad \textcolor{gray}{\method{} + restore} & \textcolor{gray}{97.8} & \textcolor{gray}{96.3} & \textcolor{gray}{73.8} & \textcolor{gray}{89.6} \\
    \quad \textcolor{gray}{\method{} + restore$^\dagger$} & \textcolor{gray}{\textbf{97.8}} & \textcolor{gray}{\textbf{93.8}} & \textcolor{gray}{\textbf{78.8}} & \textcolor{gray}{\textbf{90.4}} \\
    \midrule
    \multicolumn{5}{@{}l}{\emph{Xiaomi-Robotics-1}} \\
    \quad Policy alone & 83.3 & 56.3 & 20.0 & 54.4 \\
    \quad RPent~\cite{harnessvla} & 88.9 & 53.8 & 27.5 & 58.0 \\
    \quad PyRUA-Lean~\cite{pyrualean} & 90.0 & \textbf{76.3} & 36.3 & 68.4 \\
    \quad \method & 90.0 & 73.8 & 43.8 & 70.0 \\
    \quad \textcolor{gray}{\method{} + restore} & \textcolor{gray}{93.3} & \textcolor{gray}{90.0} & \textcolor{gray}{62.5} & \textcolor{gray}{82.4} \\
    \quad \textcolor{gray}{\method{} + restore$^\dagger$} & \textcolor{gray}{\textbf{93.3}} & \textcolor{gray}{\textbf{88.8}} & \textcolor{gray}{\textbf{68.8}} & \textcolor{gray}{\textbf{84.0}} \\
    \bottomrule
  \end{tabular}}
\end{table}

\subsection{Setup}
\label{sec:exp:setup}

\paragraph{Benchmark and protocols.}
We use the 50 target tasks of RoboCasa365~\cite{robocasa365}, with 18 atomic-seen, 16 composite-seen, and 16 composite-unseen tasks that have no pretraining demonstrations. \cref{tab:main} follows the setting of HexaShell~\cite{hexashell}, the leading entry of the leaderboard, with seeds 20--49 in pretraining kitchens (1{,}500 cells). The other tables use seeds 1--5 in the target kitchens, which are unseen in pretraining (250 cells). Each baseline runs with its official code and settings, and \method{} searches each cell for at most 45 minutes. A cell is solved when the success check of the environment passes.

\paragraph{Policies and baselines.}
We build on two frozen policies, the WAM Awomo-0.5I~\cite{awomo} and the VLA Xiaomi-Robotics-1~\cite{xiaomirobotics1}. On each policy we compare with the policy executed alone, RPent (Harness VLA~\cite{harnessvla}), and PyRUA-Lean~\cite{pyrualean}, and we report the published results of HexaShell~\cite{hexashell} and Auriga~\cite{auriga}. HexaShell plans with GPT-6-Astra and acts by inverse kinematics, and Auriga plans with GPT-6-Astra through code and tools without a learned policy. Auriga, PyRUA-Lean, and RPent read the conditions of the success check and their live values. \method plans and verifies with Qwen3.8-Flash-Next~\cite{qwennext} without thinking, and executes with the frozen policy and analytic actions.

\paragraph{Search.}
\method runs at two information tiers. In the target tier, our main setting, verifiers see camera views only, ground objects with SAM3~\cite{sam3} and VLX-Seek~\cite{omailab2026vlxseek}, and judge with the VLM; the P tier reads simulator predicates and object poses as a reference. Without restore, a failed Step is retried or replanned from the current state; rows marked ``+ restore'' also return to saved checkpoints. Experience is disabled except in \cref{sec:exp:memory}. \cref{fig:arch} shows the system architecture and \cref{fig:qualcells} verified paths on three tasks.

\begin{figure}[H]
  \centering
  \includegraphics[width=\textwidth]{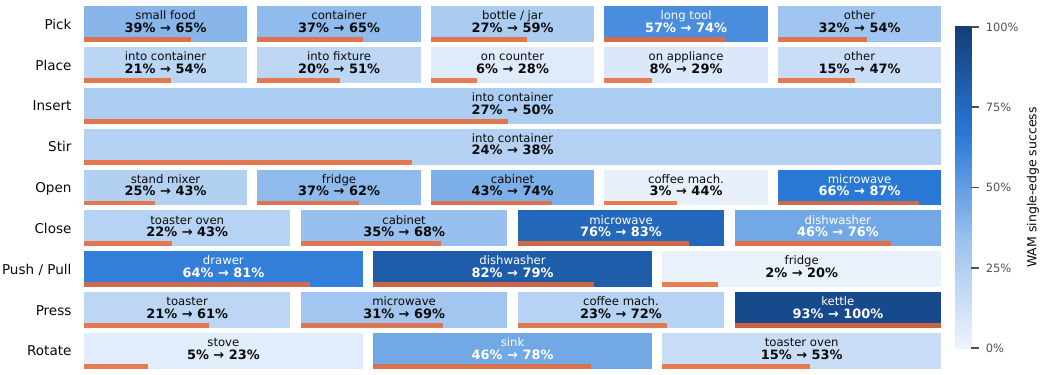}
  \caption{\textbf{The deficits of the WAM are object-specific, and the search recovers much of them} (P tier). Per skill and object category: single-edge success of the WAM (color) \textrightarrow{} share of Steps completed by some candidate (orange bar); categories with fewer than 30 segments omitted.}
  \label{fig:heatmap}
\end{figure}

\subsection{Results on the Official Protocol}
\label{sec:exp:main}

HexaShell attains the best overall success (85.6\%, \cref{tab:main}) with GPT-6-Astra at its highest reasoning setting and up to two hours per episode. With Qwen3.8-Flash-Next without thinking and at most 45 minutes per cell, \method reaches 78.7\% with Awomo-0.5I and the highest atomic success of all methods (95.4\%), 15.4 points above the policy alone and 11.5 above RPent; with Xiaomi-Robotics-1 the gains are 6.3 and 3.1. When backtracking to saved checkpoints is allowed, causal verification tells the search where to return: resuming from the checkpoint of the layer whose condition broke raises success to 90.6\%, above HexaShell, and to 99.6\% when progress is verified with simulator state.

\begin{figure}[H]
  \centering
  \includegraphics[width=0.72\linewidth]{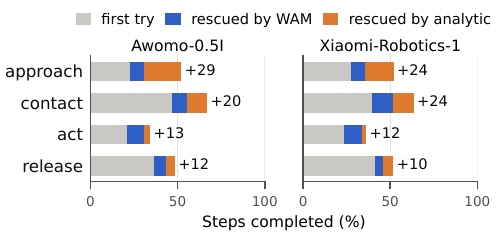}
  \caption{\textbf{Search rescues Steps that the first candidate fails, and who rescues depends on the phase.} Share of reached Steps completed by the first candidate (grey) or rescued later by the WAM or analytic actions (agent protocol).}
  \label{fig:candprofile}
\end{figure}

\subsection{Comparison with Agent Harnesses}
\label{sec:exp:gen}

In target kitchens unseen in pretraining (\cref{tab:gen}), \method without restore reaches 75.6\% with Awomo-0.5I, above Auriga (73.2\%), which plans with GPT-6-Astra and reads the success conditions, and above PyRUA-Lean (74.4\%) and RPent (65.2\%) on the same policy. With Xiaomi-Robotics-1 it reaches 70.0\%, above PyRUA-Lean (68.4\%) and RPent (58.0\%), and the gain over the policy alone is largest on composite-unseen tasks (32.5\% to 53.8\% with Awomo-0.5I, 20.0\% to 43.8\% with Xiaomi-Robotics-1). Backtracking raises success to 89.6\% and 82.4\%, within 1.6 points of simulator verification, indicating that the remaining failures arise from the capability limits of the policies themselves.

\subsection{Experience Retrieval}
\label{sec:exp:memory}

\begin{table}[H]
  \centering
  \caption{\textbf{Experience retrieval.} Success (\%) without $\rightarrow$ with retrieved experience, on 150 target-kitchen cells (50 tasks, 3 seeds each; Awomo-0.5I, without restore). Each row matches experience on the layers the search decomposes into.}
  \label{tab:memory}
  \footnotesize
  \setlength{\tabcolsep}{6pt}
  \begin{tabular*}{\linewidth}{@{\extracolsep{\fill}}lcc@{}}
    \toprule
    Decomposition and matching & 10 min & 45 min \\
    \midrule
    Task & 38 $\rightarrow$ 48 & 39 $\rightarrow$ 52 \\
    Task, Subtask & 41 $\rightarrow$ 52 & 45 $\rightarrow$ 56 \\
    Task, Manipulation & 44 $\rightarrow$ 57 & 55 $\rightarrow$ 63 \\
    All four layers & 47 $\rightarrow$ \textbf{65} & 61 $\rightarrow$ \textbf{67} \\
    \midrule
    All four layers, random records & 47 $\rightarrow$ 23 & 61 $\rightarrow$ 26 \\
    \bottomrule
  \end{tabular*}
\end{table}

Experience comes from the causal search trees of the restoring search on the official protocol (\cref{tab:main}), indexed by their task decompositions; at each node, records matched on the same layers give the VLM action candidates and instructions to adopt, edit, or replan from. Experience helps more the finer it is matched (\cref{tab:memory}). Within 10 minutes, matching on the Task alone raises success by 10 points and matching on all four layers by 18, since a finer index retrieves more similar tasks and actions and the search reuses steps of a successful path instead of exploring for them. At 45 minutes, success with experience still rises from 52\% on the Task to 67\% on all four layers, but the gain over the same decomposition narrows to 6 points, because the search without experience also succeeds more given time; experience mainly saves time. Random records lower success to 23\% and 26\%, since unrelated records act as noise that leads the VLM into wrong attempts.

\subsection{Search Trees as a Causal Data Engine}
\label{sec:exp:engine}

\paragraph{Where the WAM fails.}
The search trees locate the deficits of the WAM by skill, object, and failure class. A single WAM edge places objects into containers in 21\% of cases but on counters in 6\%, turns stove knobs in 5\%, and opens coffee-machine lids in 3\% (\cref{fig:heatmap}). For both policies, most rejected edges either miss the target during approach or drop the object during act (supplementary material). Replays show that the WAM itself opens the gripper: in 6 of 7 restored drops the grasp held for 150 steps and a 3\,cm lift, and 301 of 400 drop edges contain an opening command within six actions of the loss. At 681 contact checkpoints where another candidate succeeded, the WAM fails all its draws at 56\%, a missing capability rather than bad sampling.

\paragraph{What the search adds.}
When the first candidate fails, another one at the same checkpoint completes 10 to 29 more points of the reached Steps with both policies (\cref{fig:candprofile}). Analytic actions rescue most approaches, where geometry decides, and the WAM most acts, where contact decides. Act stays lowest after search (34\% and 36\%), so it is the main target of fine-tuning.

\paragraph{Fine-tuning on the deficits.}
The search trees supply teachers where the WAM fails. At a release checkpoint where eight WAM draws all fail, seven expanded release and clear-away candidates succeed under a strict check, the object placed and still for 20 steps, and repeating them succeeds 21 of 21. 78 such segments from 60 training cells train a LoRA~\cite{lora} expert on the frozen WAM. At the release checkpoints of 18 held-out cells, the expert succeeds in 62.2\% of draws against 10.4\% for the base WAM and 11.8\% with as many random segments, so a release needs about 1.6 draws instead of 9.6. As an extra release candidate, it raises the search from 75.6\% to 78.8\% (197 of 250 cells), since releases succeed earlier and fewer failed releases are retried.

\subsection{Ablations}
\label{sec:exp:ablation}

\begin{table}[H]
  \centering
  \caption{\textbf{Ablations} on the agent protocol (Awomo-0.5I, with restore), success in \%.}
  \label{tab:ablation}
  \footnotesize
  \setlength{\tabcolsep}{4pt}
  \resizebox{0.82\linewidth}{!}{%
  \begin{tabular}{@{}lcccc@{}}
    \toprule
    Variant & Atomic & Comp.\ seen & Comp.\ unseen & All \\
    \midrule
    \method{} + restore & \textbf{97.8} & \textbf{96.3} & \textbf{73.8} & \textbf{89.6} \\
    \midrule
    \multicolumn{5}{@{}l}{\emph{Search strategy}} \\
    \quad retry every failure at its Step & 96.7 & 93.8 & 67.5 & 86.4 \\
    \quad w/o checking held goals & 93.3 & 91.3 & 63.8 & 83.2 \\
    \quad w/o replanning & 91.1 & 90.0 & 61.3 & 81.2 \\
    \midrule
    \multicolumn{5}{@{}l}{\emph{Verification and candidates}} \\
    \quad w/o SAM3 and VLX grounding & 95.6 & 92.5 & 66.3 & 85.2 \\
    \quad w/o analytic actions & 96.7 & 93.8 & 68.8 & 86.8 \\
    \quad w/o instruction edits & 97.8 & 95.0 & 70.0 & 88.0 \\
    \bottomrule
  \end{tabular}}
\end{table}

\begin{figure}[H]
  \centering
  \includegraphics[width=0.72\linewidth]{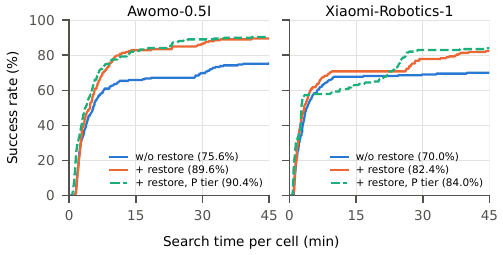}
  \caption{\textbf{Success over search time on the agent protocol} (\cref{tab:gen}). Most cells are solved early, and restoring keeps adding successes.}
  \label{fig:t2time}
\end{figure}

Each row removes one component of the search (\cref{tab:ablation}). Verifying every Step does not make the search greedy, since a verified Step can still cause a later failure, such as a grasp that leaves no feasible placement; the search therefore backtracks along the causal path to where the broken condition was set. Retrying every failure at its own Step is greedy, and a locally verified prefix may not lead to success (86.4\%). Unchecked earlier goals break unnoticed, so the search does not know where to backtrack (83.2\%). Without replanning, it cannot escape a wrong plan or a Step beyond the policy (81.2\%). Without SAM3 and VLX grounding, the VLM confirms progress less precisely (85.2\%). Removing analytic actions narrows the action space (86.8\%), and removing edits fixes each Step to its first instruction (88.0\%). Over search time (\cref{fig:t2time}), most cells are solved within 10 minutes; restoring keeps adding successes afterwards, reaching 89.6\% and 82.4\% at 45 minutes against 75.6\% and 70.0\% without restore.

\subsection{Analysis}
\label{sec:exp:analysis}

The WAM follows task-style goals, not atomic commands: a stage goal completes a placement in 6 of 8 draws against 2 of 8 for the task sentence, and swapping the instruction for another Step of the same skill changes the action error by only $-4\%$ to $+19\%$, against $+514\%$ between demonstrations that name different knobs.

\FloatBarrier
\section{Conclusion}
\label{sec:limits}

\method makes a frozen world action model reliable on long-horizon tasks by changing how its actions are composed rather than changing the model. Three choices carry the effect: the goal comes from the task's own success check and every plan is simulated against it; a step commits only when the environment confirms its conditions; and a failure is charged to the step whose condition it broke, so recovery happens where the error was made, up to replanning inside the same tree. Finished trees then become memory of verified conditions, not recorded motions.

\section*{Resource Use and Non-Commercial Research Notice}
This paper uses Awomo-0.5I (\url{https://github.com/Awomo-WestlakeDI/Awomo-0.5}) and VLX-Seek (\url{https://github.com/om-ai-lab/VLX-Seek}). The authors confirm that these resources were used in this work solely for non-commercial academic research and were not used for any commercial activity.

\section*{LLM Usage Statement}
OpenAI Codex and Anthropic Claude were used to assist with drafting and editing the manuscript, drawing the figures, literature and formatting lookup, inspection of research artifacts, and \LaTeX{} compilation checks. All technical claims and experimental results were supplied and checked by the authors, who take responsibility for the final content.

{
    \small
    \bibliographystyle{ieeenat_fullname}
    \bibliography{treeharness}
}

\clearpage
\appendix
\label{sec:supp}
\providecommand{\todo}[1]{{\color{red}[TODO: #1]}}

This supplement follows the order of the main paper: setup details and baselines (\cref{sec:supp:setup}), per-task results (\cref{sec:supp:pertask}), VLX grounding (\cref{sec:supp:method}), four-layer trees from demonstrations (\cref{sec:supp:demo}), experience retrieval (\cref{sec:supp:exp}), the data engine (\cref{sec:supp:attr}), search-driven policy improvement (\cref{sec:supp:ft}), further analysis (\cref{sec:supp:analysis}), and limitations (\cref{sec:supp:limits}).

\section{Setup Details}
\label{sec:supp:setup}

\paragraph{Information tiers.}
Both tiers share the same hierarchical search but differ in the information available to their verifiers and to their analytic action generators. The P tier reads simulator predicates such as contacts, joint positions, and object poses. The target tier reads only camera views: SAM3 and VLX-Seek ground the objects, and the VLM compares the views before and after an edge. In both tiers, task success is the success check of the environment. Analytic candidates that read simulator geometry, such as IK-planned placement and centred grasps, exist only in the P tier; in the target tier, analytic actions use object poses grounded from the camera views.

\paragraph{Acceptance.}
Every executed candidate is recorded with its instruction, actions, and the state it reaches, including candidates that fail verification. An accepted candidate creates a checkpoint and extends the path; a rejected one creates no checkpoint, but its actions were executed and count toward the budget. Each condition a verifier checks is read as true, false, or unknown. A candidate is accepted only when its Step conditions, the conditions of any Manipulation or Subtask completed by that Step, and all previously achieved Subtask goals are verified as true; an unknown reading, for example an occluded object or an unparseable VLM answer, never creates a checkpoint. Task success is the success check of the environment, not the completion of the plan.

\paragraph{Restore.}
Without restore, the next candidate starts from the state the previous one left, including the effects of rejected attempts. The current Step stays open until it is verified; a goal reached earlier and found broken leaves the set of held goals and must be reached again, and a revised plan starts from the current state rather than from an earlier prefix. Retries, instruction edits, replanning, and alternative decompositions all follow this rule, as on a real robot. With restore, the search may return to any checkpoint on the causal path of a failure, which restores the simulator state and the plan at that checkpoint. The failed attempt stays in the tree with its cost. A restored branch opens a new WAM session and loads into it the episode memory saved at the checkpoint, the observation history and internal state of the WAM; branches from one checkpoint therefore share the simulator state and the WAM memory and differ only in their sampling seeds and the candidate executed. Restore is a simulator capability and is not claimed for a real robot.

\paragraph{Attribution and commitment.}
Failure attribution operates at the level of verified task conditions. Each failed condition sets the scope of recovery within the task hierarchy: a Step failure triggers local candidate replacement, a Manipulation failure restarts the corresponding object interaction, and a broken Subtask goal triggers recovery of that goal while previously verified progress is preserved whenever its conditions remain satisfied. A Task condition that is still false while the task is unfinished is not a failure, and when several conditions fail at once the highest broken layer decides. This organization avoids restarting the whole task after a local failure and restricts further exploration to the affected part of the search tree. The action tree keeps both accepted and rejected executions, so alternative candidates from matched checkpoints can be compared. Matched candidate comparisons are constructed from restored checkpoints, whereas consecutive attempts without restoration are treated as recovery sequences rather than controlled comparisons. Attribution therefore serves two purposes: it directs recovery during search, and it identifies the execution deficits used for capability improvement. The first verified candidate at a node is kept; if it later leads to a dead end, such as a grasp that leaves no feasible placement, the search returns along the causal path to the checkpoint where the broken condition was set.

\paragraph{Search settings.}
\cref{tab:supp:settings} lists the settings shared by all our runs, which differ only in the cells, the policy, the information tier, restore, and, in the experience experiments, the experience index. The time limit counts everything from the first planning call to the end of the search, including planning, failed candidates, restores, and verification.

\begin{table}[H]
  \centering
  \caption{\textbf{Search settings} of all runs in the main tables.}
  \label{tab:supp:settings}
  \footnotesize
  \setlength{\tabcolsep}{4pt}
  \begin{tabular}{@{}l p{0.56\linewidth}@{}}
    \toprule
    Setting & Value \\
    \midrule
    Time per cell & at most 45 minutes \\
    Candidates per expansion & 8, of which 4 are WAM draws \\
    Search depth & 8 nested expansions below a checkpoint \\
    WAM instruction layers & Task, Manipulation, Step \\
    WAM draws per node & 4 over the three layers \\
    Length of a WAM edge & up to 20 chunks of 16 actions \\
    Stop of an edge & 3 chunks without progress \\
    WAM memory & kept across committed Steps \\
    Planner and verifier & Qwen3.8-Flash-Next, thinking off, 256-pixel images \\
    Grounding (target tier) & SAM3 and VLX-Seek \\
    Simulator instances & 2 per cell \\
    Parallelism & 12 nodes of 8 H20 GPUs per run \\
    \bottomrule
  \end{tabular}
\end{table}

Search depth bounds how far alternative branches are expanded below one checkpoint before the search backs off; it does not bound the number of Steps of a task. The WAM is instructed at the Task, Manipulation, and Step layers but not at the Subtask layer: a Subtask is a goal state rather than an action, and the Manipulation instruction already names the object, the operation, and the goal it serves, whereas the WAM responds poorly to a bare goal state (\cref{sec:supp:analysis}). The 4 WAM draws of an expansion are spread over the three instruction layers, and the remaining slots hold analytic, retrieved, or expert candidates.

\paragraph{Baselines.}
\cref{tab:supp:baselines} summarizes how each compared method is run. RPent and PyRUA-Lean run with their official code on the same policies and cells as ours; HexaShell and Auriga are reported from their publications. HexaShell writes its task notes on earlier seeds of the same kitchens, so the composite-unseen split is not zero-shot for it. For PyRUA-Lean, cells interrupted by infrastructure faults were resumed, and we report the cumulative result.

\begin{table}[H]
  \centering
  \caption{\textbf{Settings of the compared methods.} Budget per episode; information beyond the camera views.}
  \label{tab:supp:baselines}
  \footnotesize
  \setlength{\tabcolsep}{4pt}
  \begin{tabular}{@{}l l l p{0.2\textwidth} p{0.24\textwidth}@{}}
    \toprule
    Method & Source & Planner & Budget & Information \\
    \midrule
    Policy alone & official eval., our policies & -- & one episode & cameras, proprioception \\
    RPent & official code, our policies & Qwen3.8-Flash-Next & official default & success-check source and live values \\
    PyRUA-Lean & official code, our policies & Qwen3.8-Flash-Next & official default; faulted cells resumed & live values of the success check \\
    HexaShell & published & GPT-6-Astra, xhigh & 2 h, 40/100 replies & RGB-D; task notes from seeds 0--19 \\
    Auriga & published & GPT-6-Astra, high & 100 requests & success-check source and live values \\
    \bottomrule
  \end{tabular}
\end{table}

\section{Per-Task Results}
\label{sec:supp:pertask}

\cref{tab:supp:pertask} lists, for each task, the cells of the official protocol solved by \method{} with Awomo-0.5I in the target tier, without and with restore (Tab.~1 of the main paper). Restore helps most on composite tasks.

\begin{table}[H]
  \centering
  \caption{\textbf{Per-task results on the official protocol.} Cells solved out of 30 by \method{} with Awomo-0.5I in the target tier. Once: without restore; Rest.: with restore; 1{,}180 and 1{,}359 of 1{,}500 in total.}
  \label{tab:supp:pertask}
  \footnotesize
  \setlength{\tabcolsep}{3.5pt}
  \begin{tabular}{@{}lrr@{\hspace{12pt}}lrr@{\hspace{12pt}}lrr@{}}
    \toprule
    \multicolumn{3}{@{}l}{\emph{Atomic seen}} & \multicolumn{3}{l}{\emph{Composite seen}} & \multicolumn{3}{l}{\emph{Composite unseen}} \\
    Task & Once & Rest. & Task & Once & Rest. & Task & Once & Rest. \\
    \midrule
    CloseBlenderLid & 19 & 29 & DeliverStraw & 23 & 30 & ArrangeBreadBasket & 22 & 27 \\
    CloseFridge & 30 & 30 & GetToastedBread & 11 & 23 & ArrangeTea & 22 & 27 \\
    CloseToasterOvenDoor & 30 & 30 & KettleBoiling & 23 & 29 & BreadSelection & 28 & 29 \\
    CoffeeSetupMug & 26 & 30 & LoadDishwasher & 28 & 29 & CategorizeCondiments & 9 & 20 \\
    NavigateKitchen & 30 & 30 & PackIdenticalLunches & 22 & 26 & CuttingToolSelection & 18 & 26 \\
    OpenCabinet & 29 & 30 & PreSoakPan & 29 & 30 & GarnishPancake & 30 & 30 \\
    OpenDrawer & 29 & 29 & PrepareCoffee & 16 & 22 & GatherTableware & 11 & 15 \\
    OpenStandMixerHead & 29 & 29 & RinseSinkBasin & 24 & 30 & HeatKebabSandwich & 6 & 11 \\
    PickPlaceCounterToCabinet & 30 & 30 & ScrubCuttingBoard & 30 & 30 & MakeIceLemonade & 25 & 26 \\
    PickPlaceCounterToStove & 29 & 30 & SearingMeat & 14 & 22 & PanTransfer & 18 & 27 \\
    PickPlaceDrawerToCounter & 29 & 30 & SetUpCuttingStation & 23 & 27 & PortionHotDogs & 15 & 24 \\
    PickPlaceSinkToCounter & 30 & 30 & StackBowlsCabinet & 27 & 29 & RecycleBottlesByType & 13 & 18 \\
    PickPlaceToasterToCounter & 30 & 30 & SteamInMicrowave & 23 & 28 & SeparateFreezerRack & 13 & 23 \\
    SlideDishwasherRack & 29 & 30 & StirVegetables & 20 & 25 & WaffleReheat & 22 & 27 \\
    TurnOffStove & 27 & 29 & StoreLeftoversInBowl & 27 & 29 & WashFruitColander & 25 & 27 \\
    TurnOnElectricKettle & 30 & 30 & WashLettuce & 26 & 30 & WeighIngredients & 22 & 27 \\
    TurnOnMicrowave & 30 & 30 & & & & & & \\
    TurnOnSinkFaucet & 29 & 30 & & & & & & \\
    \midrule
    Total (of 540) & 515 & 536 & Total (of 480) & 366 & 439 & Total (of 480) & 299 & 384 \\
    \bottomrule
  \end{tabular}
\end{table}

\section{VLX Grounding}
\label{sec:supp:method}

This section describes how objects named in the task tree are grounded across language, camera views, and the simulator.

\subsection{VLX Semantic Grounding}
\label{sec:supp:vlx-grounding}

\paragraph{Motivation.}
Task language, rendered observations, simulator entities, and task-success signals may refer to different objects. Without a shared identity, an observed inconsistency cannot be attributed to planning, execution, or verification. We therefore introduce a semantic--physical grounding layer. During search, it localizes the objects named in the task tree for the target-tier verifiers and for analytic actions; offline, it is also used to reconstruct and validate trees.

\begin{figure}[H]
  \centering
  \includegraphics[width=\textwidth]{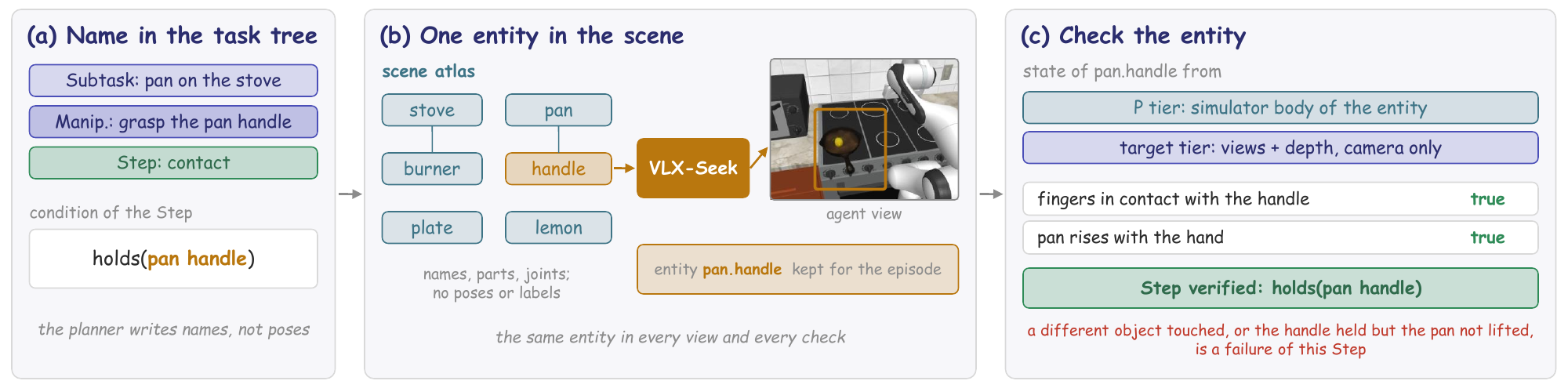}
  \caption{\textbf{VLX semantic grounding.} (a) The task tree names objects, not poses. (b) VLX-Seek matches the name against the scene atlas and the camera views, and the resulting entity is kept for the episode. (c) The verifier checks that entity, with simulator state in the P tier and the camera views in the target tier. Frame: PanTransfer, scene 35.}
  \label{fig:supp:vlx-grounding-architecture}
\end{figure}

\paragraph{Atlas.}
For each scene, we build the atlas shown as the VLX atlas in the architecture figure of the main paper: objects, parts, parent--child relations, joints, semantic aliases, and visual references; it holds names and part relations but no poses, trajectories, or success labels. VLX-Seek~\cite{omailab2026vlxseek} matches a task reference or a visual mention against this atlas and returns an episode-consistent \texttt{entity\_id} with its relations, evidence frames, and confidence. Both tiers use the same interface. The P tier links the entity to its simulator identifier and reads its pose; the target tier keeps an episode-local identity and localizes the entity in the camera views with SAM3 and depth, which also gives the poses used by analytic actions.

\paragraph{Alignment.}
The VLM interprets objects, relations, and interaction purposes; VLX performs indexed identity matching and relation lookup. Physical claims about the grounded entity are then checked with simulator signals in the P tier and with the camera views in the target tier. The atlas is a reference for identities, not for actions, and does not replace the decisions of the planner.

\paragraph{Benefits.}
Compared with asking a VLM to rediscover object identities in every request, atlas lookup is faster and provides more stable and consistent references. On a real robot, the atlas would have to come from object models or online detection, which we have not validated. Removing SAM3 and VLX grounding lowers restoring search from 89.6\% to 85.2\% (Tab.~4 of the main paper). This ablation measures what grounding contributes to the search; it is not an evaluation of verifier accuracy against simulator predicates, which we leave to future work.

\section{Four-Layer Trees from Demonstrations}
\label{sec:supp:demo}

The demonstrations of RoboCasa365 are not produced by our search, so reconstructing them into four-layer trees tests the decomposition independently: whether human demonstrations fall into the same Task, Subtask, Manipulation, and Step layers, and whether the four-layer index recurs across kitchens.

\paragraph{Reconstruction.}
\label{sec:supp:trajectory-tree}

\begin{figure}[H]
  \centering
  \includegraphics[width=\textwidth]{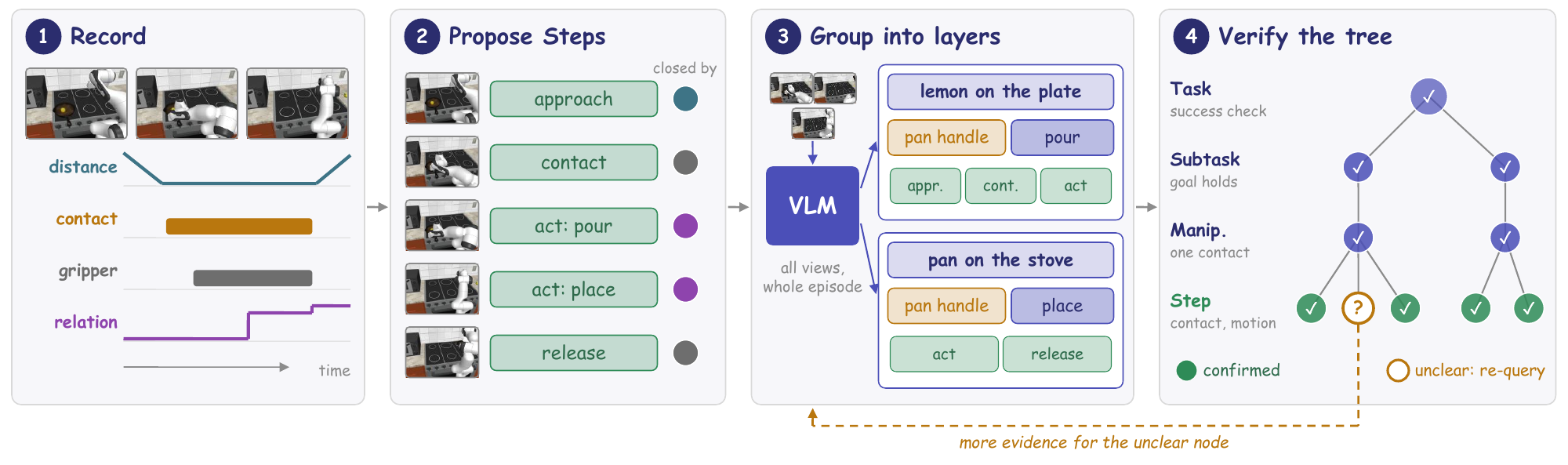}
  \caption{\textbf{Reconstructing a four-layer tree from a recorded demonstration.} Example: an official PanTransfer demonstration (scene 35), in which the robot grasps the pan handle, pours the lemon onto the plate, and returns the pan to the stove. (1) The recording provides multi-view frames and signals of hand distance, contact, gripper state, and object relations. (2) A Step closes where one of these signals changes; the dot gives the signal that closes it. (3) The VLM reads the frames of all views over the whole episode, groups the Steps of one contact into a Manipulation with its object part and operation, and assigns each Manipulation to the goal state it serves; both Manipulations here continue the same grasp of the pan handle. (4) Every node is verified with physical evidence, from contact and motion for Steps to the success check for the Task; an unclear node is queried again with more evidence and otherwise kept as unknown.}
  \label{fig:supp:trajectory-tree}
\end{figure}

Given a trajectory $\tau=\{(o_t,a_t,s_t)\}_{t=0}^{T}$, we scan it in temporal order. At frame $t$, the system reads the rendered observation, action, and state, computes distance, contact, relative-motion, joint, and gripper evidence, and updates the current phase. VLX maps visual or linguistic mentions to an episode-consistent entity. A short temporal window assigns the frame to \texttt{approach}, \texttt{contact}, \texttt{act}, \texttt{release}, or a derived \texttt{relocate}/\texttt{wait} mode, so isolated noisy frames do not create boundaries. When a phase transition, interaction end, or contradiction is detected, the system closes the current segment and sends that segment with its context to the VLM; otherwise it advances to $t+1$.

VLX supplies entity identity and relations, while physical evidence checks whether the grounded interaction occurred. The VLM infers the interaction purpose, groups segments into Subtasks and Manipulations, and marks failed attempts and retries. We attach the recorded actions to their Steps and assemble \texttt{Task}$\rightarrow$\texttt{Subtask}$\rightarrow$\texttt{Manipulation}$\rightarrow$\texttt{Step}. A final consistency pass checks identities, frame intervals, physical changes, and task outcomes before the tree is exported.

\paragraph{Validation.}
Of 32{,}146 official pretraining demonstrations, 31{,}590 have the frames and signals needed for reconstruction. 27{,}802 of the resulting trees are physically consistent: every Step is supported by contact, distance, and motion evidence, and the tree ends with the success of the task. The remaining 3{,}788 are kept as needing review rather than forced into the layers. On the 18{,}727 trees that also pass identity review (287 tasks, 271{,}032 nodes), we query each node by its four-layer address in the trees of other scenes of the same task. The full address recurs for 99.97\% of Task, 84.17\% of Subtask, 46.97\% of Manipulation, and 48.38\% of Step nodes, and falling back from Step to Task and Step covers 99.74\%. Goals recur across kitchens, whereas the object roles and operations of Manipulations and Steps depend more on the scene, which is why experience is retrieved from the finest matching layer down (Sec.~4.4 of the main paper). Coverage measures how often a similar record exists; it is not a success rate.

\paragraph{Agreement with the search.}
We also compare the decompositions found by the search with those of the demonstrations. For the 34 tasks that have both demonstrations and successful cells of \method{} + restore on the official protocol (composite-unseen tasks have no demonstrations), we pair each of 868 successful search plans with a random demonstration tree of the same task and, as a control, with one of a random other task. \cref{tab:supp:agree} shows that the same-task pairs agree two to three times as often as the control on the number of manipulated objects, the number of Subtasks, and how each object is handled; the median object count per task matches in 30 of the 34 tasks. Most Subtask disagreements come from grouping: a demonstration may state one goal for two objects, such as both ice cubes in the blender, where the search keeps one Subtask per object. Step phases are not compared, since every Manipulation of a search plan uses the same four phases, whereas a demonstration is segmented from its own motion. The decompositions the search finds without demonstrations therefore resemble how the tasks are performed by people.

\begin{table}[H]
  \centering
  \caption{\textbf{Agreement of search plans with demonstrations.} Share of 868 pairs of a successful search plan and a demonstration tree that agree.}
  \label{tab:supp:agree}
  \footnotesize
  \setlength{\tabcolsep}{5pt}
  \begin{tabular}{@{}lcc@{}}
    \toprule
    Agreement on & Same task & Other task \\
    \midrule
    Number of manipulated objects & 79.3 & 33.6 \\
    Number of Subtasks & 72.9 & 37.9 \\
    Grasped and non-grasped objects & 45.0 & 17.7 \\
    \bottomrule
  \end{tabular}
\end{table}

\section{Experience Retrieval Details}
\label{sec:supp:exp}

\paragraph{Source.}
Experience comes from the search trees of \method{} + restore on the official protocol (Tab.~1 of the main paper), all in pretraining kitchens. Every node of these trees becomes a record, successful or not. The target kitchens of the experience experiments never appear in these trees, and records of the evaluated cell are excluded in addition. Records are retrieved only for the same task.

\paragraph{Keys and values.}
The key of a record is its four-layer address: the task; the effect of its Subtask, such as an object inside a container or a door open, without object names; the role of the object and the operation of its Manipulation; and the kind of Step. The value holds what the main paper lists: the decomposition the node belongs to, the instructions sent to the WAM, the outcome of each candidate with its failure layer, and keyframes of the node. Successful WAM Steps also keep their action sequences, so that they can be offered again. Analytic actions keep their outcome but not their parameters, which belong to the scene in which they ran, and no coordinates or poses are stored.

\paragraph{Query and use.}
When the search expands a Step, it queries the records of the same task from the finest address down: all four layers, then Task, Subtask, and Step, then Task and Step, stopping at the first level with records. Successful records are ranked by the number of cells in which they succeeded, and at most two that the node has not yet tried are offered; failed records at the same address are shown alongside them. The object names of a retrieved instruction are rewritten into the objects of the current scene. The VLM receives these records as context and uses them to replan a Subtask after a recorded decomposition, to edit an instruction after one that worked, to reuse a verified action sequence as an extra candidate, and to rank the candidates of the node, while failed records tell it what did not work in a similar situation. A candidate taken from experience is accepted only if its outcome passes the same verification as any other candidate; a past success is never taken as evidence that it works in the current scene.

\paragraph{Retrieval configurations and action reuse.}
The configurations of Tab.~3 of the main paper restrict matching to the corresponding layers of the address. The full configuration uses the complete four-layer address and relaxes it as above when no exact record exists; each configuration searches over the decomposition of the same depth, so a coarser index is paired with a coarser decomposition. Reused action sequences are the WAM's native action chunks, which command the end effector relative to its current pose; they are replayed from the current state without coordinate transformation, enter the candidate set like any other candidate, and are committed only if the current verification passes.

\paragraph{Hierarchical experience reuse.}
The four-layer index retrieves experience at the granularity the current search needs. Task- and Subtask-level records provide decomposition and recovery context, and Manipulation- and Step-level records provide execution guidance, including instructions and action candidates that succeeded before. Fine matching reduces ambiguity when a closely related interaction exists, and the coarse fallback keeps coverage when it does not. Successful records suggest executable alternatives, and failed records help the planner avoid repeating unsuccessful choices. Retrieval changes which candidates are considered and in what order; it never bypasses verification in the current environment.

\section{Data Engine Details}
\label{sec:supp:attr}

\paragraph{Failure classes.}
Each rejected edge of a P-tier search with Awomo-0.5I is labeled twice from the simulator facts at its start and end. Its \emph{class} names what went wrong: \emph{not near}, the hand did not reach the target; \emph{dropped}, a held object was lost; \emph{no effect}, the action ran but the condition of the Step was not met; \emph{undid a done Step}, a state completed earlier was undone; \emph{grasp missed}, the hand reached the object without grasping it; \emph{wrong object}, the hand went to another object of the same kind; \emph{no contact}, the hand neared a part without touching it; \emph{part did not move}, a touched part stayed still or the object was still held at release; and \emph{out of time}, the budget ended while the edge was still progressing. Its \emph{source} says why the node was not completed: the \emph{WAM} failed and no other candidate completed the node in these records; no suitable \emph{analytic} or skill candidate existed; a \emph{wrong candidate} was tried first and a later one succeeded at the same node; or the \emph{budget} ended. A WAM failure therefore means that no rescue was observed, not that the WAM can never complete the Step. Target-tier checkpoints store no simulator facts, so the labels exist for the P tier only.

\begin{figure}[H]
  \centering
  \includegraphics[width=0.72\linewidth]{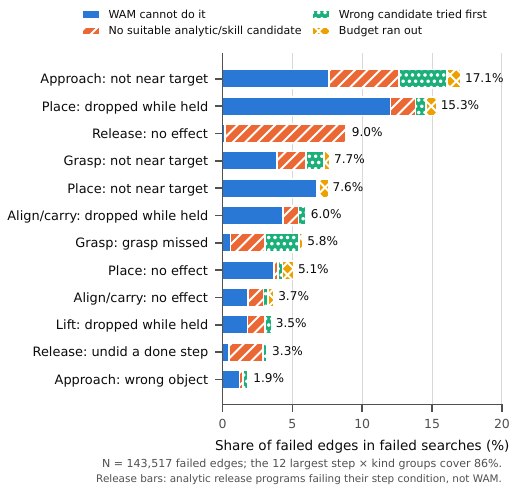}
  \caption{\textbf{Failure classes by Step} (P tier, Awomo-0.5I). The 12 largest groups of Step and class, covering 86\% of 143{,}517 rejected edges of failed searches. Colors give the source of the failure as defined in \cref{tab:supp:failclass}; release bars are analytic release programs whose placement condition failed.}
  \label{fig:supp:failattr-stage}
\end{figure}

\begin{figure}[H]
  \centering
  \includegraphics[width=0.72\linewidth]{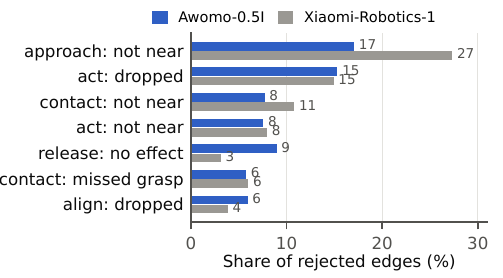}
  \caption{\textbf{Both policies fail in the same places} (P tier). Share of rejected edges in failed searches by Step and failure class; Awomo-0.5I: 143{,}517 edges, Xiaomi-Robotics-1: 58{,}962. Missing the target during approach and dropping the object during act lead for both.}
  \label{fig:supp:failattr}
\end{figure}

\cref{tab:supp:failclass} lists all classes over the 143{,}517 rejected edges of failed searches, and \cref{fig:supp:failattr-stage} shows the 12 largest groups of Step and class. Half of the rejected edges are WAM failures (50.6\%), and only 5.4\% of rejected edges are directly attributed to budget exhaustion; this is a share of edges, not of failed tasks. Reaching and dropping dominate. Ineffective releases and undone Steps are mostly analytic programs whose placement condition fails, and missed grasps are often rescued later by another candidate, so they reflect the order in which candidates are tried more than a missing capability. Both policies fail in the same places (\cref{fig:supp:failattr}).

\begin{table}[H]
  \centering
  \caption{\textbf{Failure classes of rejected edges} (P tier, Awomo-0.5I; 143{,}517 rejected edges of failed searches). Share: of all rejected edges, in \%; Steps: the Step phases with the largest shares; Source: composition of the class, in \%.}
  \label{tab:supp:failclass}
  \footnotesize
  \setlength{\tabcolsep}{5pt}
  \begin{tabular}{@{}lrlrrrr@{}}
    \toprule
    & & & \multicolumn{4}{c}{Source} \\
    \cmidrule(l){4-7}
    Class & Share & Steps & WAM & Analytic & Wrong cand. & Budget \\
    \midrule
    not near & 34.0 & approach 17.1, contact 7.7, act 7.6 & 54 & 26 & 14 & 6 \\
    dropped & 26.6 & act 15.3, align 6.0, lift 3.5 & 72 & 18 & 7 & 3 \\
    no effect & 18.9 & release 9.0, act 5.1, align 3.7 & 32 & 54 & 6 & 8 \\
    undid a done Step & 6.5 & release 3.3, act 1.4, approach 1.1 & 29 & 54 & 13 & 3 \\
    grasp missed & 6.1 & contact 5.8 & 14 & 40 & 40 & 6 \\
    wrong object & 4.1 & approach 1.9, act 1.1, contact 0.9 & 66 & 16 & 14 & 4 \\
    no contact & 2.1 & contact 1.6 & 19 & 49 & 30 & 3 \\
    part did not move & 1.6 & act 1.3 & 73 & 16 & 3 & 8 \\
    out of time & $<$0.1 & -- & 20 & 20 & 0 & 60 \\
    \midrule
    all & 100 & act 32.3, approach 21.9, contact 16.8 & 51 & 32 & 12 & 5 \\
    \bottomrule
  \end{tabular}
\end{table}

\paragraph{Atomic skills.}
The heat map of the main paper groups Steps by atomic skill and object category. Each Manipulation is cut into segments with one dominant skill each, following the vocabulary of RoboAtom~\cite{roboatom}; approach and pose adjustment are merged into the neighbouring segment. Pour occurs in the 50 tasks only as placing a mug under a spout and is counted as Place. The 226 raw interaction patterns are mapped to the 11 skills of \cref{tab:supp:skills}; the full mapping is released with the code. The search completes more Steps than a single WAM edge for every skill except Push, which has only 52 Steps. Place, Rotate, and Stir remain the weakest: the WAM completes fewer than a quarter of their Steps alone, and the search fewer than half.

\begin{table}[H]
  \centering
  \caption{\textbf{Atomic skills} (P tier, Awomo-0.5I). Segments and Steps: instances in the search trees; WAM: share of single task-level WAM edges that complete their Step; Search: share of Steps completed by some candidate, in \%.}
  \label{tab:supp:skills}
  \footnotesize
  \setlength{\tabcolsep}{5pt}
  \begin{tabular}{@{}llrrrr@{}}
    \toprule
    Skill & Definition & Segments & Steps & WAM & Search \\
    \midrule
    Pick & approach, contact, and lift or carry of a free object & 13{,}839 & 24{,}426 & 38.5 & 64.6 \\
    Place & align, act, and release of a held object & 10{,}004 & 13{,}373 & 15.4 & 44.5 \\
    Open & open a hinged part & 1{,}691 & 3{,}892 & 26.7 & 59.2 \\
    Close & close a hinged part & 1{,}309 & 2{,}373 & 29.1 & 53.8 \\
    Rotate & turn a knob, sink handle, or faucet & 1{,}274 & 2{,}402 & 17.3 & 45.1 \\
    Press & press a button, switch, or toaster lever & 1{,}107 & 2{,}631 & 23.6 & 63.1 \\
    Pull & pull a drawer or rack open & 471 & 1{,}097 & 61.7 & 78.6 \\
    Insert & place a straw into a cup & 203 & 408 & 26.7 & 49.3 \\
    Stir & stir with the spatula of StirVegetables & 130 & 209 & 23.4 & 37.8 \\
    Move & base motion only & 39 & 98 & 75.1 & 90.8 \\
    Push & push a drawer or rack closed & 28 & 52 & 70.2 & 67.3 \\
    \bottomrule
  \end{tabular}
\end{table}


\section{Search-Driven Policy Improvement}
\label{sec:supp:ft}

This section tests the data engine of the main paper as a closed loop: whether the search trees discover deficits and yield targeted supervision (\cref{sec:supp:ftdata}), whether it repairs them (\cref{sec:supp:ftcap}), how efficiently it adapts (\cref{sec:supp:ftscale}), whether the repaired skills improve the search (\cref{sec:supp:ftsearch}), and whether the loop can be repeated (\cref{sec:supp:ftiter}). We focus on three prominent capability deficits identified in the search trees (\cref{tab:supp:failclass,tab:supp:skills}): release, the act phase of placement, and rotation of knobs and faucets. We call the resulting adapters skill experts, where a skill may be a whole manipulation skill or one execution phase of it.

\subsection{Deficit-Targeted Teacher Data}
\label{sec:supp:ftdata}

A checkpoint of a skill is a deficit when eight fresh draws of the base WAM all fail a strict check of that skill, and it is recoverable when another candidate from the same checkpoint passes the check. The strict checks are defined per skill. Release requires the gripper open, no finger contact, the hand at least 10\,cm away, each finger open at least 2.5\,cm, and the object drifting at most 5\,mm over 20 native steps. Placement (act) requires the native placement relation between the object and its target with the object still held as the next Step expects. Rotation requires the target joint range reached and held for 20 steps with the hand on the knob or handle. The eight qualification draws are performed separately during teacher-data construction and do not change the inference-time candidate budget. Segments are deduplicated by snapshot and action hash. For every task, cells are split into 80\% training and 20\% test cells, and 10\% of the training cells form an admission set that selects the training step; test cells are reserved for evaluation and never used for training, model selection, or expert admission. The base WAM fails 26.7\%, 40.0\%, and 50.1\% of the release, placement, and rotation checkpoints, and the search recovers 55.4\%, 30.0\%, and 24.1\% of these deficits (\cref{tab:supp:ftdata}): release is the easiest to supervise, while teachers for placement and rotation are scarcer.

\paragraph{Deficit-targeted supervision.}
Unlike collecting successful trajectories indiscriminately, the data engine selects supervision according to the demonstrated limitations of the base WAM. A deficit checkpoint gives repeated evidence of unsuccessful execution, and a verified alternative from the same checkpoint shows that the interaction is feasible under the tested conditions. This paired construction separates recoverable deficits from cases in which no feasible teacher has been found, and it concentrates training on the states where supervision matters most for the current policy. Failed executions identify where supervision is needed, while verified successful executions provide the action targets; the benefit of this selection is measured against random and skill-matched supervision under matched budgets in \cref{sec:supp:ftcap}.

\paragraph{Simulation-assisted learning and visual execution.}
We separate the information used to construct supervision from that available to the adapted policy. Teachers are mined from the P-tier search trees, where simulator restoration and strict physical predicates enable controlled comparisons and reliable verification. The resulting supervision consists of observation--action segments, not simulator states as policy inputs. The experts retain the observation interface of the base WAM and can be incorporated into target-tier search without requiring restoration or privileged intermediate verification, so the data engine uses simulation to acquire capabilities while execution remains visual.

\begin{table}[H]
  \centering
  \caption{\textbf{Deficit-targeted teacher data} mined from the search trees of the official protocol. Ckpts: nodes of the skill; 0/8: the base WAM fails eight fresh draws; Recoverable: 0/8 checkpoints where another candidate passes the strict check; Segments: deduplicated teacher segments before the train/test split; Cells: environment instances examined, including those that yield no teacher.}
  \label{tab:supp:ftdata}
  \footnotesize
  \setlength{\tabcolsep}{3pt}
  \resizebox{0.82\linewidth}{!}{%
  \begin{tabular}{@{}lrrrrrc@{}}
    \toprule
    Skill & Ckpts & 0/8 & Recoverable & Segments & Tasks & Cells (train/test) \\
    \midrule
    Release & 6{,}921 & 1{,}845 & 1{,}023 & 1{,}971 & 40 & 480 / 120 \\
    Place (act) & 4{,}551 & 1{,}820 & 546 & 819 & 35 & 360 / 90 \\
    Rotate & 787 & 394 & 95 & 142 & 9 & 120 / 30 \\
    \midrule
    Total & 12{,}259 & 4{,}059 & 1{,}664 & 2{,}932 & -- & -- \\
    \bottomrule
  \end{tabular}}
\end{table}

\paragraph{Policy adaptation.}
We keep the training formulation and observation interface of the WAM. Each teacher segment is cut into 16-action chunks, each paired with the current and history frames, the proprioceptive state, and the task sentence. Future-frame and action targets follow the original noise conditioning of the joint rectified-flow model, with the noise level drawn as $\sigma = s u / (1 + (s-1) u)$, $u \sim U(0,1)$, and the adaptation objective is evaluated on the action prediction only. One LoRA~\cite{lora} per skill and round, of rank 8 and scale 1, is attached to the 100 linear layers of the action transformer whose widths are at least 512 (12{,}042{,}240 trainable parameters); all other weights are frozen. As in Eq.~4 of the main paper, each batch mixes teacher chunks with replay chunks from verified successful executions of other skills in the training cells at a ratio of one to one. We use AdamW with learning rate $10^{-4}$ and no weight decay, a 50-step linear warm-up followed by cosine decay to 10\% of the rate, gradient clipping at norm 1.0, and gradient accumulation over 4 chunks on one H20 GPU, for 1{,}500 steps, with three seeds per expert. The supervision-selection baselines are matched in the number of distinct training chunks, optimization steps, replay data, and model-selection protocol, so the primary experimental variable is the selection of teacher segments, not the architecture or the optimization method.

\paragraph{Model selection and admission.}
Every 100 steps the action loss is evaluated on 96 chunks of the admission cells at five fixed noise levels, and the step with the lowest loss is kept. A selected expert is admitted only if, on the admission cells, it raises strict success at deficit checkpoints of its skill and replaying the saved checkpoints of earlier successes shows no drop beyond one standard deviation of the base WAM across seeds; an expert that fails either check is discarded. Admitted experts are routed by the kind of the current Step and never replace the base WAM. Capability results (\cref{tab:supp:ft,tab:supp:ftscale}) average all three training seeds, whereas the search experiments (\cref{tab:supp:ftsearch,tab:supp:ftiter}) use admitted experts; random and skill-matched experts pass the same admission rule.

\subsection{Capability at Held-Out Checkpoints}
\label{sec:supp:ftcap}

Four policies are compared: the base WAM; \emph{random} SFT on successful segments of any Step; \emph{skill-matched} SFT on successful segments of the same skill drawn at random; and ours, on the deficit-targeted segments. At each test checkpoint the simulator state and the episode memory of the WAM are restored, and all four draw with the same eight seeds, which differ from the draws that qualified the checkpoint. Generalization is reported at three levels: \emph{unseen checkpoints} in test cells whose kitchens occur in training, \emph{unseen kitchens} whose layout and style are absent from training, and \emph{unseen tasks}, measured leave-one-task-out: all teacher and replay segments of the held-out task are excluded from training, model selection, and expert admission, and the kitchens of unseen-kitchen tests likewise appear in no training or validation data.

\begin{table}[H]
  \centering
  \caption{\textbf{Capability at held-out checkpoints} (Awomo-0.5I). Strict success of eight paired draws per checkpoint, in \%, mean of three training seeds. Unlike the release evaluation in Sec.~4.5 of the main paper, the first three rows of each skill hold only deficit checkpoints, where the base WAM failed all eight qualification draws; the last row holds checkpoints where the base WAM succeeded before. All methods share the cell-, kitchen-, and task-level splits; unseen tasks are excluded from expert adaptation, not necessarily from WAM pretraining.}
  \label{tab:supp:ft}
  \footnotesize
  \setlength{\tabcolsep}{4pt}
  \resizebox{0.82\linewidth}{!}{%
  \begin{tabular}{@{}lcccc@{}}
    \toprule
    Checkpoints & Base & Random & Skill-matched & Ours \\
    \midrule
    \multicolumn{5}{@{}l}{\emph{Release}} \\
    \quad Unseen checkpoints & 6.0 & 18.0 & 55.0 & \textbf{69.5} \\
    \quad Unseen kitchens & 5.0 & 14.0 & 43.0 & \textbf{51.0} \\
    \quad Unseen tasks & 4.0 & 8.0 & \textbf{19.0} & 16.0 \\
    \quad Base succeeded before & 78.0 & 74.0 & 82.0 & \textbf{84.0} \\
    \multicolumn{5}{@{}l}{\emph{Place (act)}} \\
    \quad Unseen checkpoints & 5.0 & 12.0 & 29.0 & \textbf{42.0} \\
    \quad Unseen kitchens & 5.0 & 10.0 & 24.0 & \textbf{31.0} \\
    \quad Unseen tasks & 4.0 & 6.0 & 15.0 & \textbf{18.0} \\
    \quad Base succeeded before & 74.0 & 70.0 & \textbf{77.0} & 76.0 \\
    \multicolumn{5}{@{}l}{\emph{Rotate}} \\
    \quad Unseen checkpoints & 4.0 & 9.0 & 31.0 & \textbf{36.0} \\
    \quad Unseen kitchens & 3.0 & 7.0 & 22.0 & \textbf{24.0} \\
    \quad Unseen tasks & 3.0 & 5.0 & \textbf{14.0} & 11.0 \\
    \quad Base succeeded before & 72.0 & 67.0 & \textbf{75.0} & 73.0 \\
    \midrule
    \multicolumn{5}{@{}l}{\emph{Macro average}} \\
    \quad Unseen checkpoints & 5.0 & 13.0 & 38.3 & \textbf{49.2} \\
    \quad Unseen kitchens & 4.3 & 10.3 & 29.7 & \textbf{35.3} \\
    \quad Unseen tasks & 3.7 & 6.3 & \textbf{16.0} & 15.0 \\
    \quad Base succeeded before & 74.7 & 70.3 & \textbf{78.0} & 77.7 \\
    \bottomrule
  \end{tabular}}
\end{table}

With the same data and compute, ours exceeds skill-matched SFT on unseen checkpoints by 14.5, 13.0, and 5.0 points and on unseen kitchens by 8.0, 7.0, and 2.0 points (\cref{tab:supp:ft}), so selecting segments at the checkpoints where the WAM fails matters beyond training on the skill. Random SFT gives limited improvements compared with skill-specific training. On unseen tasks neither selection is consistently better (16.0\% against 15.0\% on average): zero-shot transfer across tasks remains limited. Where the base WAM succeeded before, ours and skill-matched SFT keep its success within a few points, whereas random SFT lowers it.

\subsection{Data Scaling and Few-Shot Task Adaptation}
\label{sec:supp:ftscale}

Data scaling uses nested subsets of the training cells, and few-shot adaptation keeps the source-task data fixed and varies only the target-task cells; every configuration uses the same optimization budget and the fixed test set of its protocol. Targeted data is efficient: a quarter of the training cells gives 64.3\% for release, 9.3 points above skill-matched data with all cells (\cref{tab:supp:ftscale}). Without target-task data, transfer to a new task is limited for both selections, but adding a tenth of its training cells raises ours from 16.0\% to 33.0\% and a quarter to 48.0\%, ahead of skill-matched data at each step.

\begin{table}[H]
  \centering
  \caption{\textbf{Data scaling and few-shot task adaptation} (release deficit checkpoints, success in \%). For data scaling, percentages are the fraction of available training cells (unseen-checkpoint protocol). For few-shot adaptation, they are the fraction of the target task's training cells added to the source-task training set (leave-one-task-out protocol), so 0\% still trains on the other tasks. The training compute is fixed.}
  \label{tab:supp:ftscale}
  \footnotesize
  \setlength{\tabcolsep}{3pt}
  \resizebox{0.82\linewidth}{!}{%
  \begin{tabular}{@{}lcccc|cccc@{}}
    \toprule
    & \multicolumn{4}{c|}{Data scaling} & \multicolumn{4}{c}{Few-shot adaptation} \\
    & 10\% & 25\% & 50\% & 100\% & 0\% & 10\% & 25\% & 100\% \\
    \midrule
    Skill-matched & 32.0 & 47.0 & 52.0 & 55.0 & \textbf{19.0} & 28.0 & 39.0 & 55.0 \\
    Ours & \textbf{49.0} & \textbf{64.3} & \textbf{67.0} & \textbf{69.5} & 16.0 & \textbf{33.0} & \textbf{48.0} & \textbf{69.0} \\
    \bottomrule
  \end{tabular}}
\end{table}

\subsection{Search with Experts}
\label{sec:supp:ftsearch}

The experts are offered as extra candidates at the Steps of their skills, either after the first base draw or first. Every added candidate takes one of the 8 candidate slots of an expansion, so the candidate budget is unchanged; an extra base draw at the same place controls for the added attempt, and experts trained on random or skill-matched segments control for the training data. With our three experts after the first draw, success rises from 75.6\% to 79.2\% without restore and from 89.6\% to 91.6\% with restore, while an extra base draw and random experts add nothing and skill-matched experts add less (\cref{tab:supp:ftsearch}). Trying the experts first lowers the native steps by 14\% and the expansions by 19\%; without restore its success is within two cells of trying them second, so the order trades a little reliability for efficiency rather than one being clearly better. The release-only configuration uses the same expert as Sec.~4.5 of the main paper. All methods share the 250 cells and the 45-minute budget. The release expert alone gains less with restore than without, which suggests that recovery from checkpoints may already compensate for some release failures.

\begin{table}[H]
  \centering
  \caption{\textbf{Search with experts} on the 250 cells of Tab.~2 of the main paper (Awomo-0.5I, 45 minutes per cell, paired seeds). Success in \%; cost without restore relative to the base search on the same cells: median native steps, mean expansions, and median runtime. Random and skill-matched experts use the same candidate order as ours, second.}
  \label{tab:supp:ftsearch}
  \footnotesize
  \setlength{\tabcolsep}{3pt}
  \resizebox{0.82\linewidth}{!}{%
  \begin{tabular}{@{}lccccc@{}}
    \toprule
    & \multicolumn{2}{c}{Success $\uparrow$} & \multicolumn{3}{c}{Relative cost $\downarrow$} \\
    \cmidrule(lr){2-3}\cmidrule(l){4-6}
    Search & w/o rest. & rest. & Steps & Expans. & Time \\
    \midrule
    Base & 75.6 & 89.6 & 100 & 100 & 100 \\
    + extra WAM draw & 75.2 & 90.0 & 104 & 108 & 105 \\
    + random experts & 74.0 & 89.2 & 103 & 106 & 104 \\
    + skill-matched experts & 76.8 & 90.4 & 96 & 93 & 97 \\
    + release expert only, second & 78.8 & 90.4 & 95 & 92 & 96 \\
    + ours, second & \textbf{79.2} & 91.6 & 91 & 86 & 93 \\
    + ours, first & 78.4 & \textbf{92.0} & \textbf{86} & \textbf{81} & \textbf{89} \\
    \bottomrule
  \end{tabular}}
\end{table}

\subsection{Two Rounds of Improvement}
\label{sec:supp:ftiter}

After the first-round experts are admitted, the search is repeated on the training cells with the enlarged candidate pool, and deficit discovery is conditioned on the remaining failures of the current system rather than on those of the original base WAM. Persistent failures of the current candidate pool determine the targets of the next round, and additional candidate exploration from the corresponding restored checkpoints provides the verified teachers. Skills are selected by their remaining failure frequency, their success rate under the current pool, and the availability of verified teachers; in our run these are carrying and inserting (\cref{tab:supp:ftiter}). Earlier experts stay frozen and available, and new experts extend the pool without overwriting the base WAM or earlier adapters, so each round redirects data collection to the bottlenecks that remain. Every round uses the order, budget, verifiers, and test cells of \emph{ours, first} in \cref{tab:supp:ftsearch}. On the same held-out checkpoints and cells, the macro deficit success of the five skills rises from 31.9\% to 40.9\%, and whole-cell success to 79.6\% without restore and 92.8\% with restore at 24\% fewer expansions than round 0. Two rounds show that the loop repeats; they do not show where it saturates.

\begin{table}[H]
  \centering
  \caption{\textbf{Two rounds of improvement.} Top: strict success at the same held-out deficit checkpoints, with the skill's expert when one exists and the base WAM otherwise; admitted experts stay frozen in later rounds. Bottom: whole-cell search; Segments are newly collected and deduplicated before splitting, Deficit is the macro average of the five skills, and cost is relative to round 0. Deficit discovery and training use training cells only.}
  \label{tab:supp:ftiter}
  \footnotesize
  \setlength{\tabcolsep}{3pt}
  \resizebox{0.82\linewidth}{!}{%
  \begin{tabular}{@{}lcccccc@{}}
    \toprule
    Round & Release & Place & Rotate & Carry & Insert & Mean \\
    \midrule
    0 & 6.0 & 5.0 & 4.0 & 7.0 & 5.0 & 5.4 \\
    1 & 69.5 & 42.0 & 36.0 & 7.0 & 5.0 & 31.9 \\
    2 & 69.5 & 42.0 & 36.0 & 33.0 & 24.0 & \textbf{40.9} \\
    \midrule
    Round & Experts & Segments & Deficit & w/o rest. & rest. & Expans./Time \\
    \midrule
    0 & -- & -- & 5.4 & 75.6 & 89.6 & 100 / 100 \\
    1 & release, place, rotate & 2{,}932 & 31.9 & 78.4 & 92.0 & 81 / 89 \\
    2 & + carry, insert & 600 & \textbf{40.9} & \textbf{79.6} & \textbf{92.8} & \textbf{76 / 86} \\
    \bottomrule
  \end{tabular}}
\end{table}

\section{Further Analysis}
\label{sec:supp:analysis}

\paragraph{Instructions.}
The WAM follows task-style goals but not atomic commands. Prompted with primitive commands such as \emph{move up} or \emph{open the gripper}, its actions show a direction cosine of about zero with the commanded motion, and a wrong command behaves like any other. Prompted with a task-style goal for the current stage, it completes a placement from a fresh episode in 6 of 8 draws, against 2 of 8 with the full task sentence. Fine-tuning does not change this by itself. A rank-16 LoRA on the action transformer, trained on 209 verified stage segments from pretraining kitchens, lowers the held-out action loss from 0.0153 to 0.0093, while the gap between the losses under a wrong and the correct instruction stays at 0.0057 and 0.0055, since every training segment is paired only with its correct instruction. The held-out action error of the base WAM shows the same pattern. On held-out segments of the search trees, replacing the instruction with that of another Step or object of the same skill and tasks changes the error by only $-4\%$ to $+19\%$, whereas on official demonstrations, whose four instructions name four different knobs, the error rises by $514\%$. The WAM is therefore sensitive to task-style instructions that point to different goals but not to finer wording within one skill, and fine-tuned experts do not become systematically more sensitive ($-9\%$ to $+26\%$ on the same segments). This explains why the task-level draw is the strongest candidate at most nodes, and why the experts are routed by skill rather than switched by instruction.

\paragraph{Instruction following at different granularities.}
Sensitivity to fine-grained wording differs from the ability to execute the physical goal of an instruction. Although the base WAM does not respond consistently to primitive command variations, task-style instructions remain useful for specifying the goal at each task layer. \method{} combines this hierarchical goal specification with skill-conditioned candidate selection: the experts improve the execution of the identified stages, and the task tree decides when and where they are invoked. The improvement therefore appears as more reliable execution of decomposed instructions, without requiring the WAM to acquire arbitrary low-level linguistic control.

\paragraph{Remaining failures.}
The failures that remain sit in the contact-rich stages. Losing the object during the act Step and leaving the placement unmet at release account for about a quarter of the rejected edges, and the release failures concentrate in three tasks, which hold 76\% of them. These remaining failures are not resolved by the candidates explored at the corresponding nodes, motivating targeted adaptation for placement and carrying as well as recovery at earlier manipulation stages. Restoring simulator states, standard for search in simulation~\cite{vlaps,vvlaps,sva}, is used only by the restoring search; the search without restore runs on the same tree and verifiers.

\section{Additional Related Work}
\label{sec:supp:related}

Most concurrent work makes the policy or the agent err less. \method{} instead assumes that a frozen policy will err, and binds every node of its search tree to a task condition confirmed in the environment, so that each error can be detected, located at the layer whose condition broke, recovered from the latest checkpoint where the condition still holds, and turned into supervision.

One line improves the policy itself. Axiom-0~\cite{shu2026axiom} refines the representations and action generation of a VLA policy, and recent world action models improve long-horizon behavior inside the model: HiLo-WAM~\cite{wang2026hilo} separates long-horizon task evolution from local dynamics, HiMem-WAM~\cite{sun2026himem} and RM-WAM~\cite{miao2026rmwam} gate or select memory, progress-conditioned imagination~\cite{zhu2026imagination} adapts how predicted futures are used, and Utility-WAM~\cite{zhang2026utility} corrects action changes induced by the predicted future. These raise the chance that a single draw succeeds, but a model has no signal of its own that a drawn action has broken a task condition. They are complementary to \method{}: a stronger policy raises the acceptance rate of each candidate, and the search still verifies, locates, and recovers the failures that remain.

Another line shares our idea of adding structure or diagnosis around the policy, for other purposes. TreeFlex~\cite{li2026treeflex} lets a language agent keep a search tree of its intermediate states and choose where to resume; its nodes record where the agent has been, whereas ours record which task conditions hold, so a failure names the condition it broke. Cracking Mobile Manipulation~\cite{wang2026cracking} diagnoses failure regimes of a robot system offline and designs interventions for them; \method{} locates failures during the search and compares the failed and successful candidates of a checkpoint to obtain supervision for the deficit directly. SafeManip~\cite{huang2026safemanip} checks temporal properties along a rollout to score its safety; our conditions are checked to decide whether a candidate is accepted or the search backs off, and checking them during execution as well would be a natural extension.

\section{Limitations}
\label{sec:supp:limits}

Restore relies on resetting simulator states and is not available on a real robot; the deployable setting is search without restore. Experiments run in simulation only, so calibration, contact sensing, safety, and perception shift on hardware remain untested. The accuracy of the camera verifiers against simulator predicates has not been measured on labeled data; the grounding ablation measures their contribution to the search, not their precision. Attribution chooses the layer of recovery and does not identify the cause of a failure, and a verified prefix is locally admissible rather than globally optimal. Our policy improvement experiments are limited to two rounds of skill-specific adaptation. Although they demonstrate the feasibility of repeated improvement, the long-term scalability and saturation behavior of the data engine remain unexplored; two rounds establish the feasibility of accumulating capabilities, not sustained gains over many iterations. Deficit-targeted adaptation is most effective for identified execution deficits. Zero-shot transfer to substantially different tasks remains limited, although targeted supervision from the new task improves adaptation efficiency.

\section{Future Work}
\label{sec:supp:future}

The search without restore needs no simulator state and is the natural setting for a real robot; running it on hardware, with camera verifiers and grounding from object models or online detection, is the next step. Measuring the verifiers against labeled outcomes would turn their contribution to the search into an accuracy that can be compared across tiers and sensors. The data engine can run for more rounds and cover more skills, and whether its gains saturate, and where, is open. Retrieved experience could also carry over to other tasks by mapping the objects and destinations of a record to those of the current scene through the two task trees. Finally, the first verified candidate is admissible but not optimal, so ranking verified alternatives by cost could shorten the paths the search returns.

\end{document}